\documentclass[a4paper]{styles/svproc}
\usepackage{url}
\usepackage{graphicx}
\usepackage{wrapfig}
\usepackage{multicol}
\usepackage{footmisc}
\usepackage[english]{babel}
\usepackage[utf8]{inputenc} 
\usepackage[T1]{fontenc}    
\usepackage{hyperref}       
\usepackage{url}            
\usepackage{booktabs}       
\usepackage{nicefrac}       
\usepackage{lipsum}
\usepackage{subcaption}
\usepackage{color}
\usepackage{amssymb}
\usepackage{amsmath,amsfonts} 
\usepackage{optidef} 
\usepackage{leftindex} 
\usepackage{commath} 
\usepackage{cancel} 
\usepackage{siunitx} 
\usepackage{microtype} 
\usepackage[ruled,vlined]{algorithm2e} 
\usepackage[normalem]{ulem}   
\usepackage{stfloats} 
\usepackage{inputenc}
\usepackage{tabularx}
\usepackage{array}

\graphicspath{ {./images/} }

\begin{document}
\mainmatter              

\title{Form closure beyond rigid objects}

\titlerunning{Form closure beyond rigid objects}  

\author{Gianpietro Calugi\inst{1} \and Daniel Feliu Talegòn\inst{2} \and Manuel Giuseppe Catalano \inst{1} \and Giorgio Grioli\inst{1}\inst{3} \and Cosimo Della Santina\inst{2} \and Antonio Bicchi\inst{1}\inst{3}}

\authorrunning{Calugi et al.} 

\institute{Istituto Italiano di Tecnologia, Genova, Italy
\and Department of Cognitive Robotics Faculty of Mechanical Engineering TUDelft-Delft, The Netherlands
\and Research Center “Enrico Piaggio” and Department of Information Engineering, University of Pisa, Italy}
 
\maketitle              
\begin{abstract}
Robotic manipulation in human environments requires interaction with objects whose shape may vary significantly. While classical grasping theory provides powerful tools for rigid body manipulation, extending these concepts to deformable objects remains challenging because of internal compliance. This paper investigates how grasp \textit{immobilization} by \textit{form closure} can be generalized beyond rigid bodies. We first introduce form closure for continuously deformable objects and discuss the extension of classical results to this infinite dimensional setting. We then consider computable finite dimensional models, showing how classical grasp tests can be recovered while introducing new concepts such as selective form closure. The analysis is detailed for articulated models and briefly extended to linear deformable objects. We further study model refinement with increasing parameters, showing that geometric form closure becomes impractical, whereas \textit{dynamically stable form closure} provides an intuitive framework for immobilization of soft objects.
\end{abstract}

\section{Introduction}

Robots are increasingly expected to operate outside structured industrial environments and to interact with objects found in everyday human settings \cite{aner2025decade}. Objects are rarely ideal rigid bodies: they may bend, stretch, fold and have internal degrees of freedom. As a consequence, manipulation tasks involving everyday objects are significantly challenging. The pursuit of dexterous manipulation has long driven robotics research, particularly in the context of grasping rigid objects.

\begin{figure}[ht]
 \centering
  \begin{subfigure}{0.28\textwidth}
  \centering
  \includegraphics[width=\linewidth]{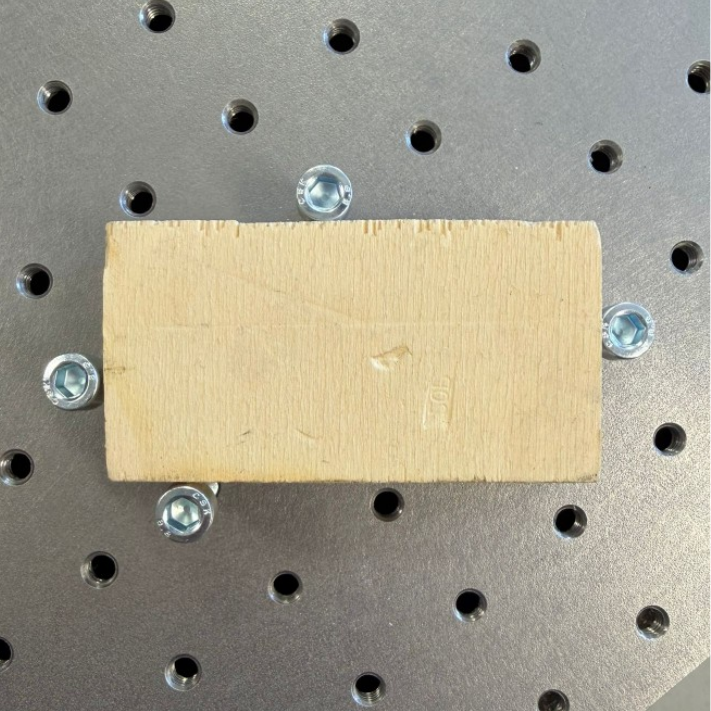} \caption{} \label{fig:bloc}
  \end{subfigure}\hfill
  \begin{subfigure}{0.28\textwidth}
  \centering
  \includegraphics[width=\linewidth]{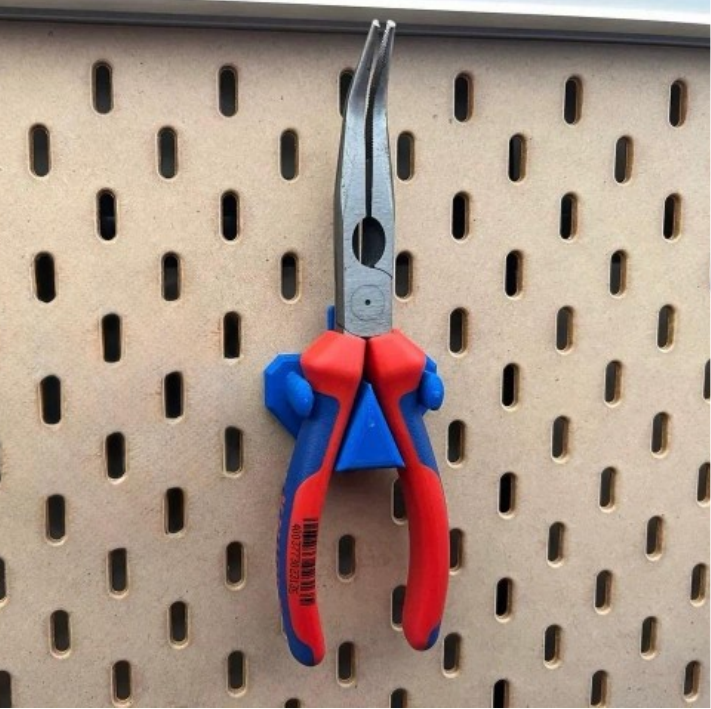}
  \caption{} \label{fig:pinza}
  \end{subfigure}\hfill
  \begin{subfigure}{0.28\textwidth}
  \centering
  \includegraphics[width=\linewidth]{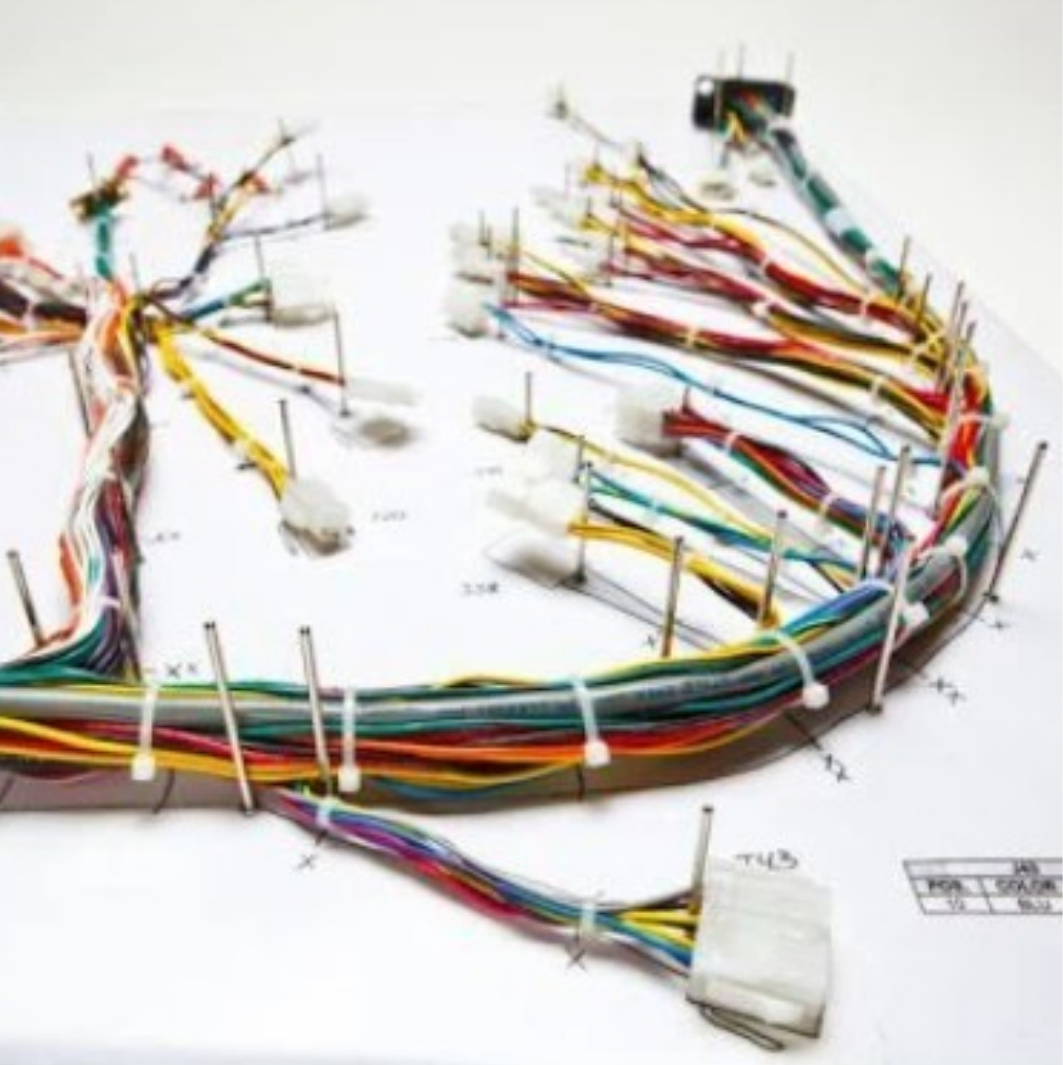}
  \caption{} \label{fig:cable harness}
  \end{subfigure}\hfill
 \caption{Potential applications of form closure extension from rigid to deformable objects. As rigid body fixturing analysis \ref{fig:bloc} benefited greatly from the concept of form closure, its extension to articulated \ref{fig:pinza} and soft objects \ref{fig:cable harness} could have a significant impact.}
 \label{fig:intro}
\end{figure}

The form closure property plays a fundamental role in the analysis of grasping mechanisms \cite{bicchi2000robotic,rimon1995configuration,elahibakhsh2004distributed}.  Originally investigated by Reuleaux \cite{reuleaux2013kinematics}, it is defined as the ability of constraining devices to prevent motions of the grasped object, relying only on unilateral contact constraints\footnote{Frictional contacts can be incorporated through a polyhedral approximation without significantly altering the generality of the analysis \cite{bicchi1995closure}.}.
The concept of partial form closure, first introduced by Lakshminarayana \cite{diziouglu1984mechanics}, has also found applications in the field of workpart fixturing design \cite{asada2003kinematic}.  Moreover, in many fine manipulation operations, human hands constrain in turn only some motions of the object while setting others free to slip, thus increasing the dexterity of manipulation \cite{pollayil2021planning}. Trinkle proposed metrics of form closure quality \cite{Trinkle}. In the same paper grasp stability was investigated via energy variation analysis. Recent surveys about form closure include \cite{li2019survey} and \cite{zhang2022robotic}. 

A complementary geometric grasping property is \textit{caging}, according to which the object is not necessarily immobilized, but is prevented from escaping from the region enclosed by the contacts \cite{kuperberg1990problems,rimon1996caging}. This concept has been formalized in robotic grasping and has been related form closure, as a weaker condition\cite{rodriguez2012caging,su2017grasping}. Gopal \cite{gopalakrishnan2004d} proposed a generalization of caging for FEM-modeled deformable objects based on energy criteria, termed \emph{deform closure analysis}.

Extending these manipulation strategies to general deformable objects needs an updated description of form closure problem that accounts for the internal compliance of bodies.

\section{From rigid to deformable objects}
\label{intro}
We begin by recalling first principles of form closure.

The kinematics of a rigid body $\mathcal{B}$ can be described by its pose $p_\mathcal{B}(t)\in SE(3)$ and twist $\xi(t) \in \mathbb{R}^{d_\mathcal{B}}$. Consider the body in a reference configuration $p_\mathcal{B}(t_0)=\bar{p}_\mathcal{B}$ and consider a set of $m$ unilateral contacts acting on body points $c_i$ with associated inward normal directions $n_i$, $i \in[1,m]$.

We will start by introducing the following definition of form closure.

\begin{definition}
A rigid body in a given pose $\bar{p}_\mathcal{B}$, subject to a set of contact 
constraints, is said to be in form closure if there exists no other pose $\bar{p}_\mathcal{B}'$  close to $\bar{p}_\mathcal{B}$ that satisfies all contact constraints.
\label{def:FmC-R}
\end{definition}

This definition is purely geometric and may be regarded as a limiting case of caging, in which the free configurations space collapses to a single configuration. In the classical grasp closure literature, such geometric definition is often replaced by a first--order analysis based on prohibited components of relative motions as $n_i^{T}\dot{c}_i\geq 0, \; \forall i \in[1,m]$. By stacking the $m$ constraints and using the fundamental formula of rigid body kinematics, one obtains
\begin{equation}
  N^{T}\mathcal{G}^{T}\xi \geq 0\,.
  \label{eq:FmC1}
\end{equation}
Here, $N=\operatorname{diag}(n_1,\ldots, n_m)$ and $\mathcal{G}$ is the grasp matrix,
  $\mathcal{G}=\begin{bmatrix}
        I_3  & \ldots & I_3\\
        S(c_1) & \ldots & S(c_m)
      \end{bmatrix}$.
$S(c_i)$ is the skew-symmetric matrix associated with the cross product by $c_i$. Throughout the paper, vector inequalities are intended componentwise. From considerations above we directly have the following

\begin{proposition} 
A sufficient condition for a set of contacts to achieve form 
closure is that, for every non zero act of motion $\xi\neq 0$, at least one contact constraint is violated.
 \label{prop:1st_orderFmC}
\end{proposition}
Such first order kinematic formulation allows form closure tests to be developed using linear programming and duality arguments. For instance, the Reuleaux--Somov condition provides a lower bound on the number of contacts required for form closure.

\begin{proposition} [\textbf{Reuleaux-Somov}]
The minimum number of contact points required to satisfy Proposition~\ref{prop:1st_orderFmC} is $d_\mathcal{B}+1$.
\label{prop:Reuleaux}
\end{proposition}

Condition \eqref{eq:FmC1} can also be reversed using the theorem of the separating hyperplane known from duality theory in linear programming.
\begin{proposition} [\textbf{Lakshminarayana}]
 A set of contact constraints is in form closure if $\mathcal{G} N$ is full row rank and there exists $y>0$ such that $\mathcal{G} N y = 0$ 
 \label{prop:Lakshminarayana}
\end{proposition}
A physical interpretation is often given to Proposition \ref{prop:Lakshminarayana}, where $y$ is the vector that collects all normal contact forces. Please note that strictly speaking the concept of "force" is inessential to form closure.

\begin{figure}[h!]
  \centering
  \begin{subfigure}{0.25\textwidth}
    \centering
    \includegraphics[width=\linewidth, angle =90]{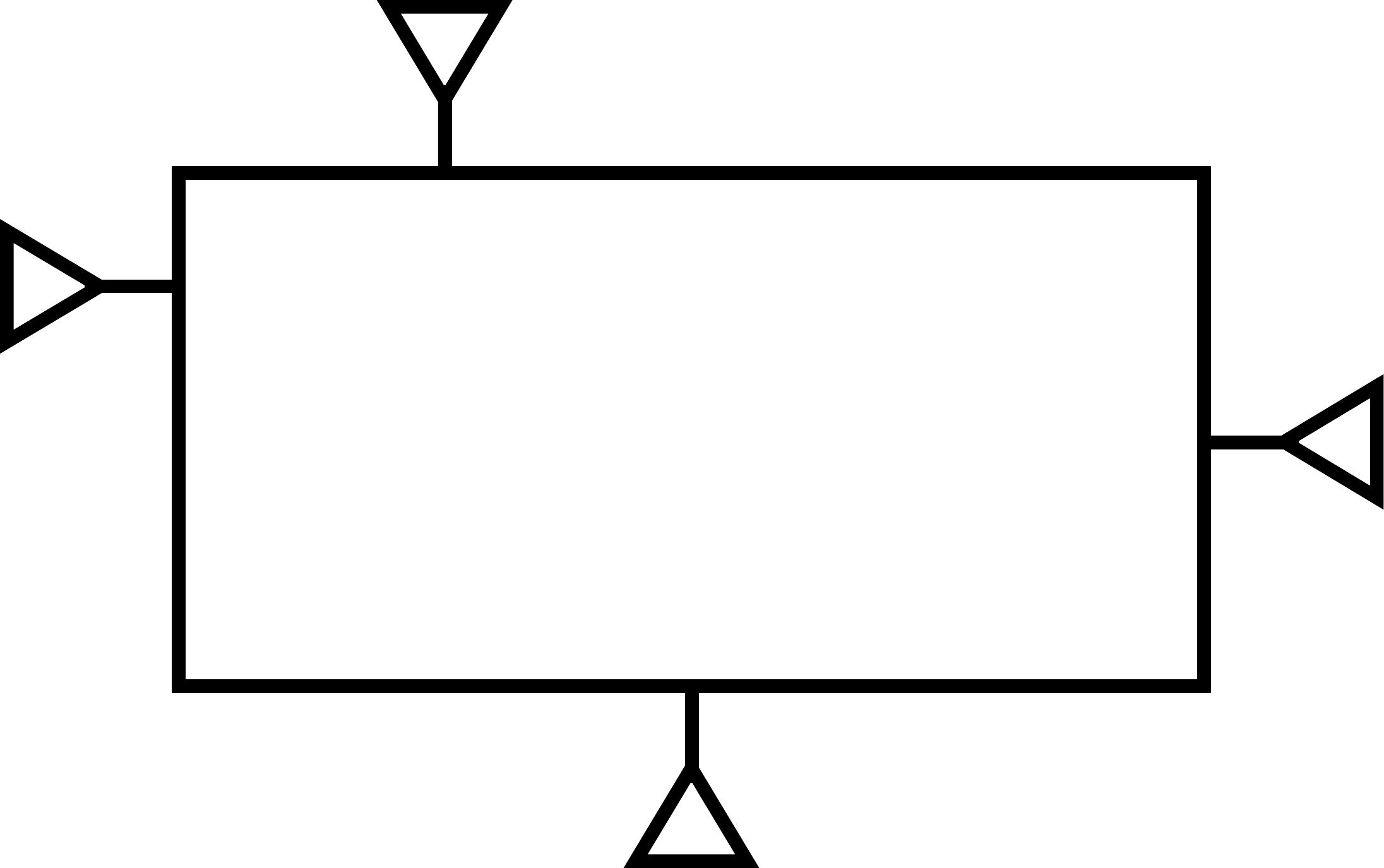}
    \caption{}
    \label{fig:SQUARES-a}
  \end{subfigure} \;\;
  \begin{subfigure}{0.20\textwidth}
    \centering
    \raisebox{3mm}{\includegraphics[width=\linewidth, angle =90]{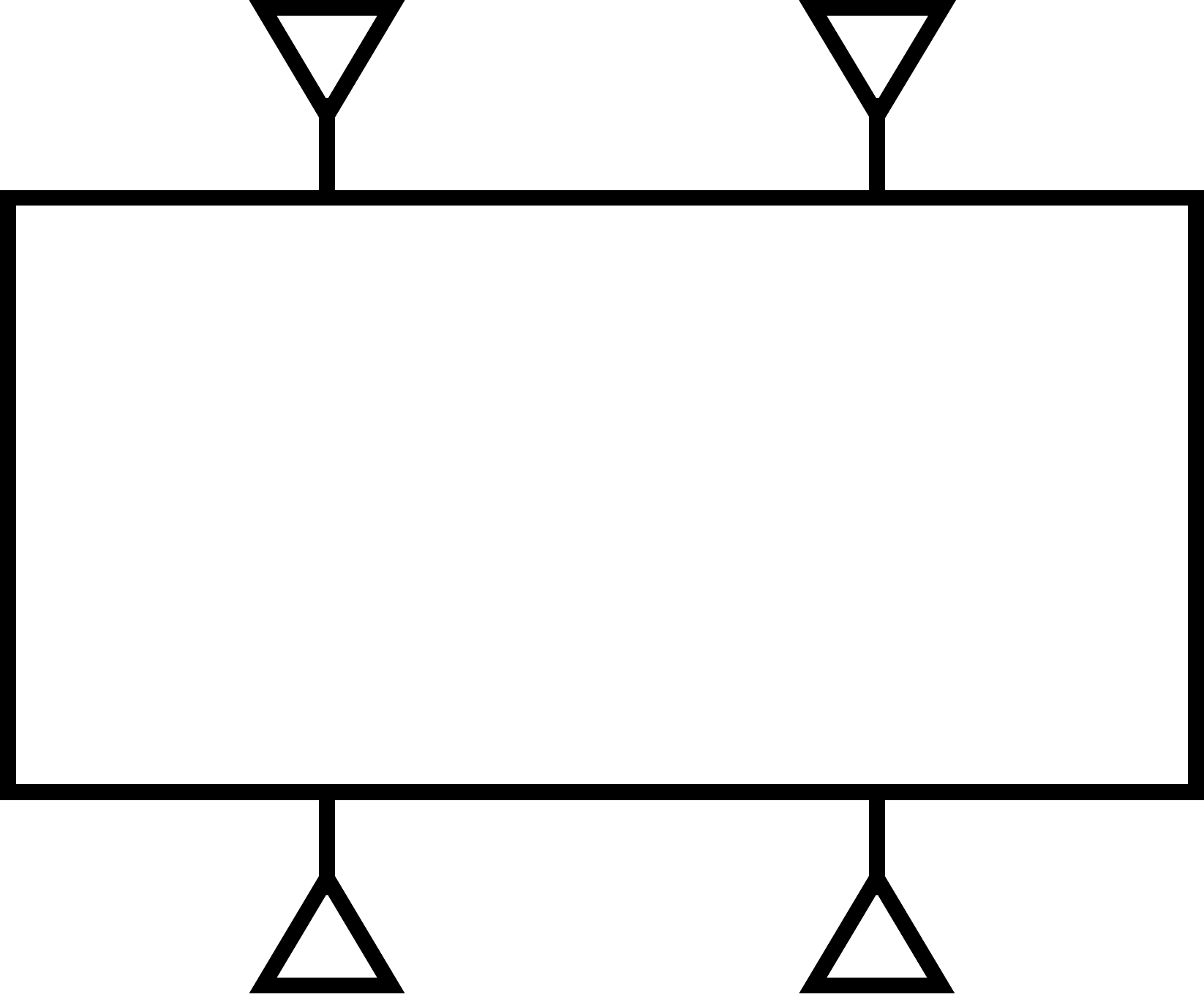}}
    \caption{}
    \label{fig:SQUARES-b}
  \end{subfigure} \;\;
  \begin{subfigure}{0.25\textwidth}
    \centering
    \includegraphics[width=\linewidth, angle =90]{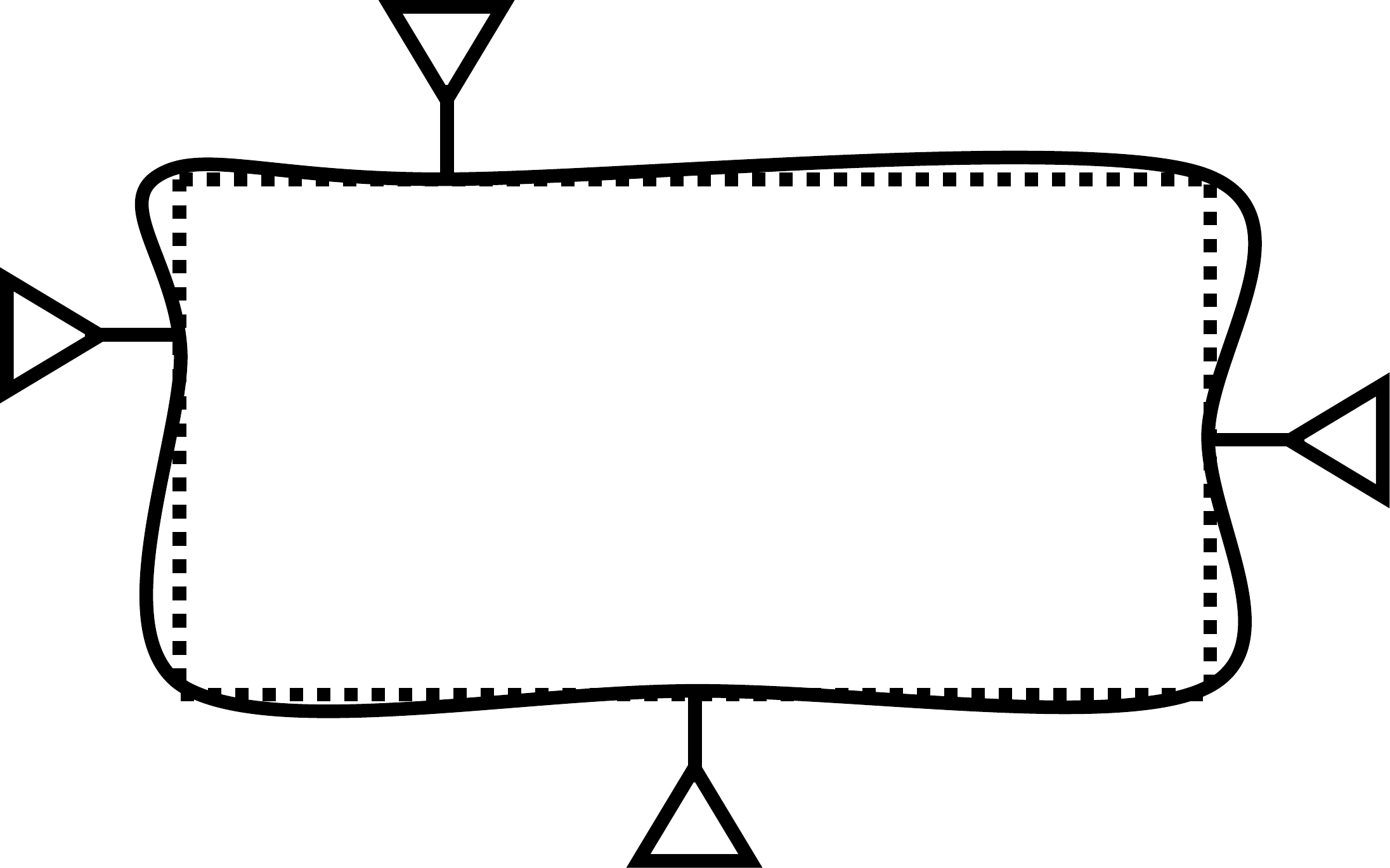}
    \caption{}
    \label{fig:SQUARES-c}
  \end{subfigure} \;
  \begin{subfigure}{0.20\textwidth}
    \centering
    \raisebox{3mm}{\includegraphics[width=\linewidth, angle =90]{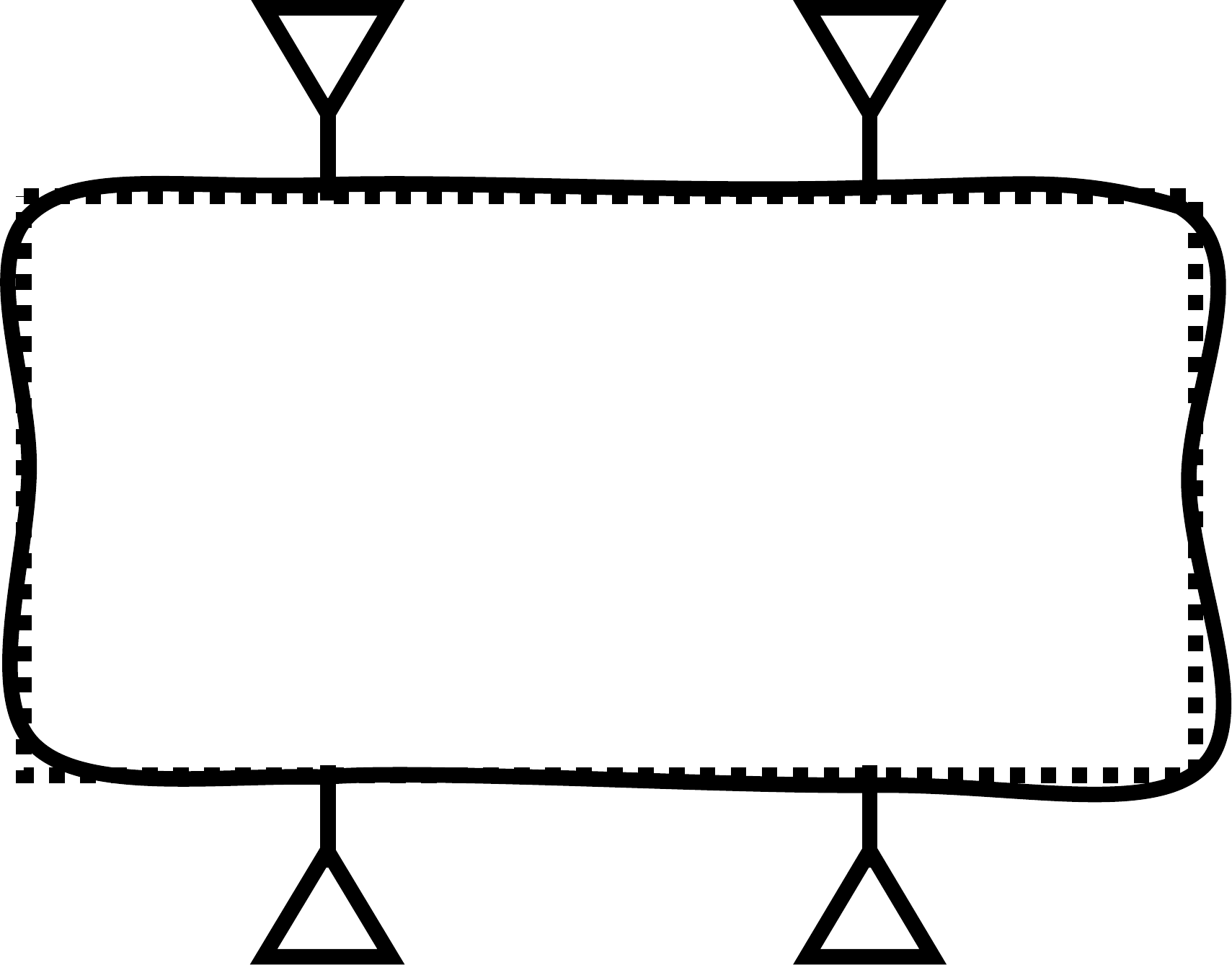}}
    \caption{}
    \label{fig:SQUARES-d}
  \end{subfigure}
\caption{The rigid 2D block is in form closure under four point contacts arranged as in \ref{fig:SQUARES-a} and in partial form closure in \ref{fig:SQUARES-b}. For a deformable object with the same initial shape and the same contact arrangements (\ref{fig:SQUARES-c}, \ref{fig:SQUARES-d}), however, notions of closure becomes more subtle: whether the object is totally or partially "immobilized" in a practical sense, depends not only on the contact geometry, but also on its constitutive properties, ranging from stiff metallic materials to highly compliant elastomers and even semi-fluid media.}
\label{fig:SQUARES}
\end{figure}

To address cases where constraints do not completely immobilize the object, but still prevent a subset of its motions, classical form closure literature \cite{asada2003kinematic} introduces the concept of {\em partial form closure} as  
\begin{definition}
A set of contact constraints is in partial form closure with respect to a subset $V \subseteq \mathbb{R}^{d_\mathcal{B}}$ if, for all object motions $w \in V$, at least one contact constraint is violated.
\end{definition}
As shown in \cite{bicchi1995closure}, the free subset of object motions $V_f =\{v\in \mathbb{R}^{d_\mathcal{B}}|N^T \mathcal{G}^T v\geq0\}$ is a convex polyhedral cone in $\mathbb{R}^{d_\mathcal{B}}$. In the example reported in Fig.~\ref{fig:SQUARES-a}, a 2D square object ($d_\mathcal{B} = 3$) is in form closure under the action of four contacts, depicted as pins to indicate a contact point and the associated, unilaterally prohibited direction of penetration. Fig.~\ref{fig:SQUARES-b} shows a similar object in partial form closure, with a set of free motions allowing vertical translations only.  

In this paper we aim to extend such considerations to non-rigid objects. For instance, what happens if we relax the rigid body assumption and consider a block of the same initial shape, with the same constraints, but made of a compliant material, as depicted in Fig.~\ref{fig:SQUARES-c} and Fig.~\ref{fig:SQUARES-d}? 

To this end, we will first describe the configuration of a deformable body and the corresponding set of contact constraints. Under the hypotheses of continuum mechanics, a deformable body can be described with a position field $\chi(s,t)$, where $s \in \Omega$ denotes a material point of the body. 
The velocity field of the body is given by $\dot{\chi}(s,t)=\frac{\partial \chi}{\partial t}$.

Let the deformable object be in a reference configuration at time $t_0$, $\chi(s,t_0)=\bar\chi(s)$, and consider a set of $m$ unilateral contacts acting on material points $s_i$, whose spatial positions are $c_i=\chi(s_i,t_0)$, $i \in[1,m]$. Each contact is associated with a direction $n_i$. At first order, the corresponding unilateral contact constraints can be written as $n_i^{T}\dot{\chi}(s_i,t_0)\geq 0, \forall i \in[1,m]$. Juxtaposing the $m$ constraints, we have $N^{T}\begin{bmatrix} \dot{\chi}(s_1,t_0)\; \hdots\; \dot{\chi}(s_m,t_0)\end{bmatrix}^T \geq 0\,$.

At this purely kinematic level, the problem resembles the rigid-body case. The main difference is that a finite set of contact points cannot generally immobilize a continuum body because of the infinite-dimensionality of vector field $\dot{\chi}(s,t)$. In this sense, the Reuleaux--Somov lower bound suggests that infinitely many constraints (possibly also arising from internal material constraints) would be required to achieve form closure, \emph{stricto sensu}, for a continuum object.

In this paper we do not address the infinitely constrained case. Instead, we aim to capture the intuitive notion that, for some materials, the block in Fig.~\ref{fig:SQUARES-c} can still be regarded as immobilized from a practical point of view. More precisely, although contact-admissible deformations may exist, they would be generated by material deformation modes that would expire in time if not sustainedly excited - hence the reference configuration may remain the unique equilibrium configuration existing in a sufficiently small neighborhood.     

This observation naturally leads to a dynamical viewpoint. Rather than asking whether nearby admissible configurations exist, we ask whether trajectories generated by small perturbations return to the reference configuration. This motivates the following definition of dynamically stable form closure.

\begin{definition}
A deformable object in a reference configuration $\bar{\chi}(s)$, subject to a set of contact constraints $\{c_i,n_i,\; i\in[1,m]\}$, is said to be in \emph{dynamically stable form closure} if every contact-admissible trajectory $\chi'(s,t)$ starting from an admissible configuration sufficiently close to $\bar{\chi}(s)$ asymptotically converges back to $\bar{\chi}(s)$. 
Alternatively, $\forall \epsilon >0, \exists \delta>0 \, \text{s.t.} \, \|\bar\chi'(s) - \bar\chi(s)\| < \delta \implies \|\chi'(s,t) - \bar\chi(s)\| < \epsilon \; \forall t$ and $\lim_{t \to \infty} \|\chi'(s,t) - \bar\chi(s)\| = 0$.
\label{def:FmC-CM}
\end{definition}

Classical form closure (henceforth referred to as "strict form closure") is recovered as a special case when the only contact-admissible trajectory is the constant trajectory $\chi(s,t)=\bar{\chi}(s)$. 

Referring back at Fig. \ref{fig:SQUARES-d}, the block is not in strict form closure, since contact admissible trajectories exist. Moreover, a vertical translation does not converge back to the reference configuration. At the same time, it does not drift away from it either. Such a property leads to the formulation of a more general dynamical form closure, which we will term dynamically stable partial form closure.
\begin{definition}
A deformable object in a reference configuration $\bar{\chi}(s)$, subject to a set of contact constraints $\{c_i,n_i,\; i\in[1,m]\}$, is said to be in \emph{dynamically stable partial form closure} if every contact-admissible trajectory $\chi'(s,t)$ starting from an admissible configuration sufficiently close to $\bar{\chi}(s)$ asymptotically converges to a local manifold, $E\ni\bar\chi(s)$, of indifferent configurations nearby $\bar\chi(s)$.
\label{def:pFmC-CM}
\end{definition}
As the number of form closure variants has increased, the following Table \ref{tab:FmCdefinitions} summarizes the notions presented in this paper. 

\begin{table}[h!]
\centering
\renewcommand{\arraystretch}{1.2} 
\begin{tabularx}{\textwidth}{|>{\raggedright\arraybackslash}p{0.25\textwidth}|>{\raggedright\arraybackslash}X|}
\hline
\textbf{Property} & \textbf{Brief description}\\
\hline
Strict form closure & Kinematic; full immobilization of all DoFs.\\
\hline
Partial form closure & Kinematic; some motions are constrained, while others remain within a cone of admissible motions.\\
\hline
Dynamically stable form closure & Dynamical; admissible motions exist, but converge back to a reference configuration.\\
\hline
Dynamically stable partial form closure & Dynamical; admissible motions converge to a set of indifferent configurations.\\
\hline
\end{tabularx}
\vspace{.3 cm} \caption{Form closure nomenclature.}
\label{tab:FmCdefinitions}
\end{table}

\section{Tests and Models}
\label{sec:tests_models}

\begin{figure}[h]
\centering
\includegraphics[width=0.6\textwidth]{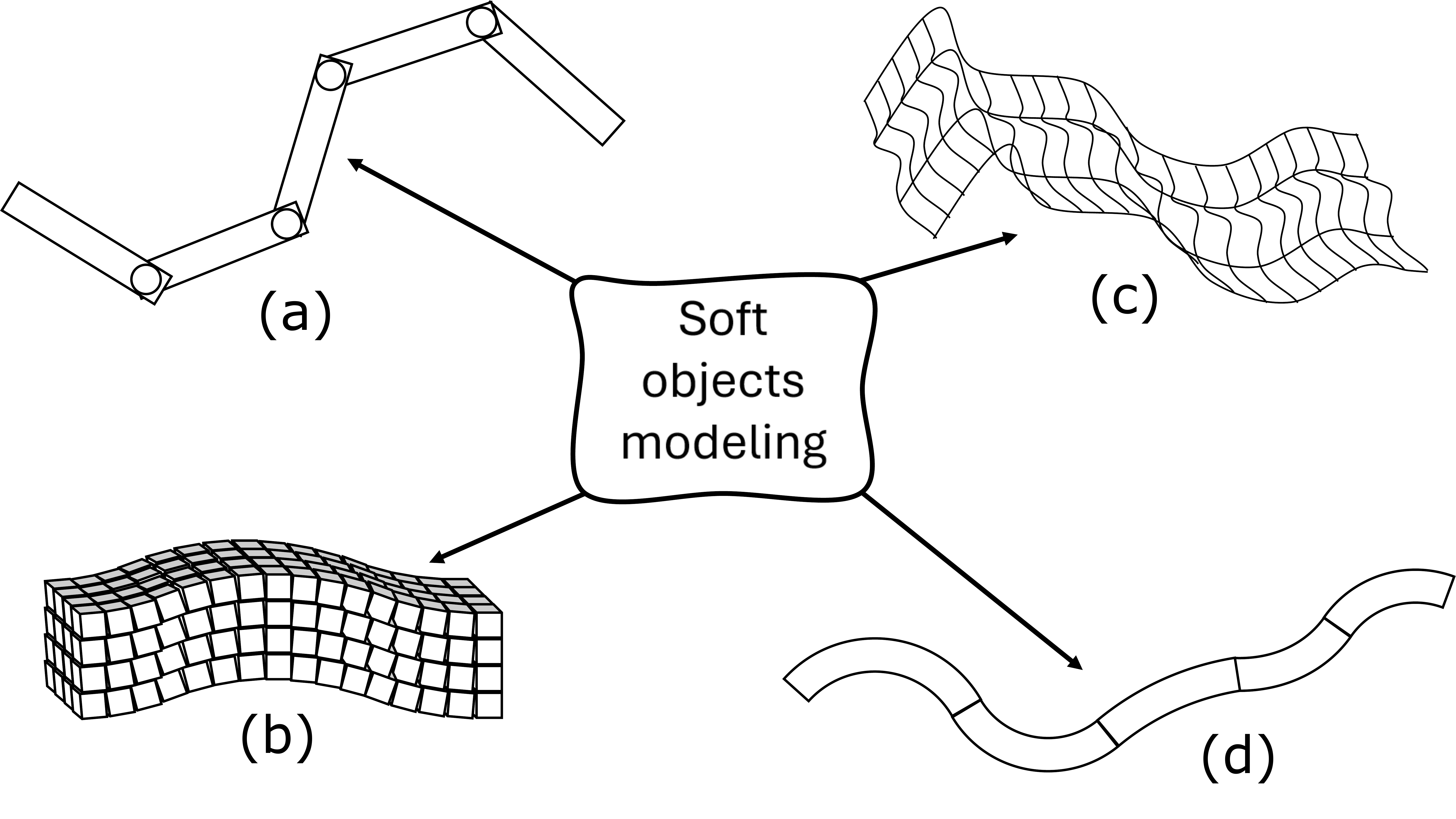}
\caption{Finite-dimensional models of deformable objects include articulated-body models (a), finite-element methods (b), strain parametrizations (c) and piecewise constant curvature representations (d).}
\label{fig:models}
\end{figure}

Testing the property of dynamically stable form closure directly for a continuum body remains challenging, as it requires the analysis of infinite-dimensional dynamical systems governed by partial differential equations. More precisely, the admissible trajectories are determined jointly by unilateral contact constraints and by the internal constitutive dynamics of the material. To make the problem tractable, deformable objects are often described through finite-dimensional approximations, discretizations, or reduced-order models \cite{armanini2023soft} (Fig.~\ref{fig:models}). Although they differ in structure and physical interpretation, all these models describe object configurations through a finite set of parameters. 

Regardless of the specific modeling tool, the continuum configuration field $\chi(s,t)$ is approximately replaced by a finite dimensional parametrization $\chi(s,x(t))$, where $x(t): \mathbb{R} \to \mathbb{R}^{d}$ is the vector of parameters used to model the soft object. The dimension $d$ represents the number of degrees of freedom of the chosen model.
A convenient choice of coordinates is the floating-base representation, in which the configuration vector is decomposed as $x(t)=[p_b(t), q(t)]$, where $p_b(t)$ is the floating base vector and $q(t)$ collects the deformation variables.  

Finite dimensional parametrization has an important consequence: the same first order kinematic tools used for rigid body form closure, i.e. Proposition \ref{prop:1st_orderFmC}, can be applied again. Let a set of $m$ unilateral contacts act on material points $s_i\in\Omega$, $i=1,\ldots,m$. The corresponding spatial contact point map is defined as $c(x) = \begin{bmatrix} \chi(s_1,x) \ldots \chi(s_m,x) \end{bmatrix}^T$. 

At the reference configuration $\bar{x}$, the contact points velocity is $\dot c = \left. \frac{\partial c}{\partial x}\right|_{\bar{x}}\dot x $. 
Let $\mathcal{G}^T=\left. \frac{\partial c}{\partial x}\right|_{\bar{x}}$ denote the contact point Jacobian associated with the chosen deformable model. If $n_i$ is the forbidden normal direction associated with the $i$-th unilateral contact and $ N=\operatorname{diag}(n_1,\ldots,n_m)$, then the stacked unilateral contact constraints can be written as 
\begin{equation}
  N^T\mathcal{G}^T \dot{x}\geq0
  \label{eq:soft_fmc}
\end{equation} 

\begin{proposition} 
A sufficient condition for a parametrized soft object to be in strict form closure is that for all non zero parameter velocity $\dot{x}\neq 0$ at least one contact constraint is violated.
\label{prop:1st_orderFmC_SOFT}
\end{proposition}

The notation in the previous equation \eqref{eq:soft_fmc} is intentionally analogous to the rigid body case \eqref{eq:FmC1}. Although the matrices $N$ and $\mathcal{G}$ have different  meanings depending on the model, the algebraic structure of the kinematic test is still the same. Therefore, leveraging on the many similarities with classical form closure theory, linear programming and duality tools developed for rigid body can be reused for finite dimensional models of soft objects. 

Note also that the formulation is not restricted to planar systems. For a spatial deformable object, $c_i$, $n_i$ $\in \mathbb{R}^3$, while the generalized coordinates $x$ may include both three-dimensional rigid-body motion and internal deformation parameters.

The strict form closure property can be checked through a linear programming feasibility analysis: 
$\text{find } \dot{x}
\;\; \text{such that} \;\;
N^{T}\mathcal{G}^{T}\dot{x} \geq 0$ .
The existence of a nonzero solution is a sufficient condition for negating the strict form closure property of a set of contact constraints.
When a strict kinematic form closure is not in effect, partial form closure can be analyzed. According to partial form closure theory, the convex polyhedral cone of contact admissible instantaneous motions can be defined as: $V_f=\left\{
 v\in\mathbb{R}^d
 \mid
N^T\mathcal{G}^T v\geq0
\right\}$.

The form closure tests introduced so far are purely kinematic. If the first order test succeeds, i.e. if $V_f=\{0\}$, then no motion is compatible with the contact constraints. However, as the number of parameters to approximate soft object behavior grows larger, model refinement leads to additional independent deformation modes that will eventually satisfy contact constraints. This, however,  does not necessarily imply that the object can undergo a persistent motion away from the reference configuration. Indeed, considering internal compliance with potential restoring effects (i.e.  springs and dampers), the contact-admissible motions may be dynamically stable. 

The cone $V_f$ collects the instantaneous motions that are not excluded by the unilateral contacts. These directions are the only ones that can potentially lead to the loss of stable form closure (Definition \ref{def:FmC-CM}) and thus must be investigated from a dynamical point of view.

Assume, therefore, that both the deformable object and its contacts are dissipative. Following the standard approach for stability analysis of constrained mechanical systems, we focus on the internal potential energy $U(x)$ of the object. Let $\bar{x}$ be the reference configuration. We want to understand if $U(\bar{x})$ is a local minimum of the potential energy along the contact admissible motions. According to KKT conditions \cite{nocedal2006numerical}, such reference configuration has to satisfy stationarity conditions, taking into account contact constraints. This happens if exists $\bar{\lambda} \geq 0$ such that
\begin{equation}
    \nabla U(\bar{x})=\mathcal{G} N \bar{\lambda},
    \label{eq:KKTequilibrium}
\end{equation}
where $\nabla U(x)$ is the gradient of $U$ with respect to the configuration parameters $x$. Lagrangian multipliers $\bar{\lambda}$ are usually interpreted as contact forces at the equilibrium. For a small admissible displacement, $x = \bar{x} + \varepsilon v$, $v \in V_f$, $\varepsilon >0$, the potential energy variation is 
\begin{equation}
\Delta U(\varepsilon v) = U(\bar{x}+\varepsilon v)-U(\bar{x}) \approx  
 \nabla U(\bar{x})^T \varepsilon v + \frac{1}{2}\varepsilon^2 v^T H_L v,
\label{eq:Taylor_expansion}
\end{equation}
where $ H_L = \nabla^2 U(\bar{x}) -\left. \frac{\partial}{\partial x}(\bar{\lambda}^TN^T\frac{\partial c}{\partial x})\right|_{\bar{x}}$ is the Hessian of the potential energy at the reference configuration, including the second-order contribution of the contact constraints. For simplicity, we are assuming that the contact normals remain constant in a neighborhood of the reference configuration, as for locally planar constraints. Substituting \eqref{eq:KKTequilibrium} into \eqref{eq:Taylor_expansion}, we get
\begin{equation} 
 \Delta U(\varepsilon v) \approx \varepsilon \bar{\lambda}^T N^T \mathcal{G}^T v + \frac{1}{2}\varepsilon^2 v^T H_L v, 
\label{eq:Taylor_expansion2}
\end{equation}
Since $v\in V_f$ and $\bar{\lambda} \geq 0$, it follows that the first term of potential energy variation on the right is always non negative. 
Admissible displacements in $V_f$ for which the  first order energy variation is strictly positive contribute to local stability and form a cone described as $V_{f,s} = \left\{ v\in V_f \mid \nabla U(\bar x)^T v > 0 \right\}$. Admissible displacements for which the first order energy variation vanishes require a second order analysis. The set of such displacements is a cone, that we will term the {\em critical cone}, defined as
\begin{equation}
V_{f,c} = \left\{ v\in V_f \mid \nabla U(\bar x)^T v =0 \right\}.
\end{equation}
It obviously holds that $V_{f} = V_{f,s}\cup V_{f,c}$. 

The critical cone can be further divided in three sub-cones, depending on the sign of the Hessian term: $V_{f,cs} = \left\{ v\in V_{f,c} \mid v^T H_L v > 0 \right\}$, $V_{f,cp} = \left\{ v\in V_{f,c} \mid v^T H_L v = 0 \right\}$, $V_{f,cu} = \left\{ v\in V_{f,c} \mid v^T H_L v < 0 \right\}$ so that $V_{f,c} = V_{f,c s}\cup V_{f,c p} \cup V_{f,c u}$. Admissible displacements along which internal energy increases are within the set $V_{f,s} \cup V_{f,cs}$. The sub-cone $V_{f,cp}$ consists of contact admissible displacements along which the internal potential energy does not change (to the second order). 

The following sufficient second-order stability criterion holds:
\begin{proposition}
\label{prop:stab_an}
An object in equilibrium configuration under a set of contact constraints is in {\em dynamically stable form closure} if $V_{f,cp}=\{0\}$ and $V_{f,cu}=\{0\}$. If $V_{f,cu}=\{0\}$, but $V_{f,cp}\neq\{0\}$, then the object is in {\em dynamically stable partial form closure}. 
\end{proposition}

Accordingly, a deformable object in dynamically stable form closure subject to small admissible perturbations will converge to the single equilibrium $\bar x$. If in dynamically stable partial form closure, perturbed displacements will converge to the region $E=\{x\in \mathbb{R}^d \;\text{s.t.}\; x=\bar{x}+\varepsilon v, \varepsilon>0, v\in V_{f,cp}\}$. By contrast, $V_{f,cu}$ contains configuration variations that generate evolutions that diverge away from the reference configuration and lead to grasp failure.

From a computational point of view, the procedure to analyze the form closure property of a grasp comprised of an object in configuration $\bar x$ with internal potential energy $U(x)$ and a set of contact points (in $\mathcal{G}$) with contact normals (in $N$), can be summarized as follows:
\begin{enumerate}
    \item Build the matrix $N^T \mathcal{G}^T$ and compute the free motion cone $V_f$;

    \item If $V_f=\{0\}$, the object is in strict form closure; otherwise check whether there exists $\bar\lambda\geq 0$ such that $\nabla U(\bar x) = \mathcal{G} N \bar\lambda$;

    \item If no such $\bar\lambda$ exists, the reference configuration is not an equilibrium under the contact constraints; otherwise, compute the critical cone $V_{f,c}$;
    
    \item If $V_{f,c}=\{0\}$, the object is in dynamically stable form closure; otherwise compute $H_L$ and the sub-cones $V_{f,cs}$, $V_{f,cp}$, and $V_{f,cu}$;
    
    \item If the sub-cone $V_{f,cu}\neq\{0\}$, then the grasp is unstable; if $V_{f,cu}=\{0\}$, but $V_{f,cp}\neq\{0\}$, then the object is in partial dynamically stable form closure. Macroscopic motions are only possible as indifferent equilibria in the cone $V_{f,cp}$; if both $V_{f,cu}=\{0\}$ and $V_{f,cp}=\{0\}$, then the object is in dynamically stable form closure.
\end{enumerate}
When $V_{f,c}\neq\{0\}$, a second-order stability margin can also be defined as 
\begin{equation}
\mu_W =
\min_{v\in V_{f,c}}
v^T H_L v
\quad \text{s.t.}\quad
v^T Wv=1,
\quad W\succ0 .
\label{eq:stability_margin}
\end{equation}
Its sign is consistent with above classification: $\mu_W>0$ corresponds to $V_{f,cp}=V_{f,cu}=\{0\}$, $\mu_W<0$ implies $V_{f,cu}\neq\{0\}$, while $\mu_W=0$ indicates a second-order dynamically stable partial form closure. Its magnitude depends on the adopted normalization $W$. Whether this margin changes as the finite-dimensional model approaches the continuum depends on the constitutive model and is left for future investigation.

The remainder of the paper develops the concepts introduced in this first part progressively. We consider articulated objects to provide the closest finite dimensional extension of classical form closure. We then introduce the notions of partial and selective form closure. The latter highlights cases in which only a subset of the object is constrained. Some examples showing the form closure properties defined are presented. Finally, it is also discussed  how model refinement leads to the loss of the strict form closure property. 

\section{Form closure for articulated objects}

Let us consider an articulated object made of $b$ rigid bodies, subject to $h$ internal constraints and $m$ contacts. Let $\xi_{j} \in \mathbb{R}^{6}$ denote the twist of the $j$-th rigid body and $X=[\xi_{1}^T,\ldots,\xi_{b}^T]^T \in \mathbb{R}^{d_b}$ be the vector that contains twists of every body.

We are interested in contact constraints that prevent the velocity of selected points $c_i$, $i = 1,\ldots,m$ from having a component along a prescribed forbidden direction $n_i$. 
As in the rigid body case, these unilateral constraints can be written as
\begin{equation}
  N^T\mathcal{G}^T X\geq0
  \label{eq:Art_FmC0}
\end{equation}
Here, $N=\operatorname{diag}(n_1,\ldots, n_m)$ and $\mathcal{G}^T X= [\dot{c}_1 \; \ldots \; \dot{c}_m]^T$ collects the velocities of all contact points. The matrix $\mathcal{G}$ can be interpreted as a generalized grasp matrix for the articulated object. Each contact contributes only to the part on which the contact point lies. Hence, $\mathcal{G}$ is made of many simple grasp matrices $\mathcal{G}_{ji}$, $j \in[1,b]$ and $i \in [1,m]$, each of which is defined as
$\mathcal{G}_{ji}=\begin{bmatrix}
        I_3 \quad S(c_i)^T 
        \end{bmatrix}^T$, if $c_i$ belongs to the $j$-th body, 
$\mathcal{G}_{ji}=0$ otherwise.

The internal kinematic constraints of the articulated object impose $C\,X=0$ where $C \in \mathbb{R}^{h \times d_b}$ is the internal constraints matrix and $d_b$ is the summation of all DoFs of all bodies. For that reason, the admissible instantaneous motions of the articulated object belong to the nullspace of $C$.

\begin{equation}
  X=Kz
  \label{eq:admitted_motions}
\end{equation}
The columns of $K \in \mathbb{R}^{d_b \times d_G}$ form a basis of $\operatorname{null}(C)$ and $z \in \mathbb{R}^{d_G}$ is the vector of pseudo-velocities. The integer $d_G$ represents the actual number of degrees of freedom of the articulated object and can be interpreted as its Gr\"ubler number \cite{grubler1917getriebelehre}.

Substituting  \eqref{eq:admitted_motions} into \eqref{eq:Art_FmC0} yields
\begin{equation} 
  N^{T}\mathcal{G}^{T}Kz \geq 0\,.
  \label{eq:ArtFmC}
\end{equation}

\begin{proposition}
A set of contact constraints is strict form closure if, for all object motions $z \in \mathbb{R}^{d_G}$, at least one contact constraint is violated.
\label{prop:ArtFmC}
\end{proposition}

The Reuleaux-Somov proposition and the Gr\"ubler formula can be combined to provide a condition on the number of contacts necessary for strict form closure:
\begin{proposition} [\textbf{Reuleaux-Somov-Gr\"ubler}]
The minimum number of contact points required to have strict form closure of an articulated body system is the system's Gr\"ubler number plus one.
\label{prop:RSG}
\end{proposition}
\begin{proof}
Since matrix $N^T \mathcal{G}^T K$ has $m$ rows and $d_G$ columns, if $m<d_G$ or $m=d_G$ and $rank(N^T \mathcal{G}^T K)<d_G$ there exists $z\neq0$ lying in the nullspace of $N^T \mathcal{G}^T K$. If, instead, $m=d_G$ and $N^T \mathcal{G}^T K$ is invertible, then a solution of $N^T \mathcal{G}^T Kz=\eta \geq 0$ can be found as $z=(N^T \mathcal{G}^T K)^{-1}\eta$. Therefore at least $d_G+1$ contacts are required.
\end{proof}

When an articulated object is considered, strict form closure is not the only relevant property. A set of contacts may fail to immobilize the whole mechanism, while still immobilizing one or more of its rigid components. This situation cannot arise in a meaningful way for a single rigid body.

A practical example is a chain held by a ring. The chain may retain several internal degrees of freedom. So, it is not in strict form closure. Nevertheless, one ring is closed, preventing it from escaping. In this sense, the object is only partially constrained, but the constraints have a selective effect on some of its parts. From previous sections we know that $X=[\xi_{1}^T,\ldots,\xi_{b}^T]^T=Kz$ is the vector collecting the twists of all bodies, parametrized by the pseudo-velocity vector $z \in \mathbb{R}^{d_G}$. Let $B_j$ be the selection matrix extracting the twist of the $j$-th body, namely $B_j X = \xi_j$. Equivalently, under the parametrization $X=Kz$, $ \xi_j = B_j K z.$ The subset $V_f=\left\{z_f \in\mathbb{R}^{d_G} \mid N^T\mathcal{G}^T K z_f\geq0\right\}$ denotes the cone of contact admissible free motions. The following definition formalizes the notion of selective form closure.
\begin{definition}
\label{Sel_def}
A set of contact constraints is said in selective form closure w.r.t. a subset of bodies $S \subseteq [1,b]$ if, for all object motions $z_f\in V_f$, $B_j K z_f=0$ $\forall j \in S$
\end{definition}

\begin{figure}[h!]
  \centering
  \begin{subfigure}{0.24\textwidth}
    \centering
    \includegraphics[width=\linewidth]{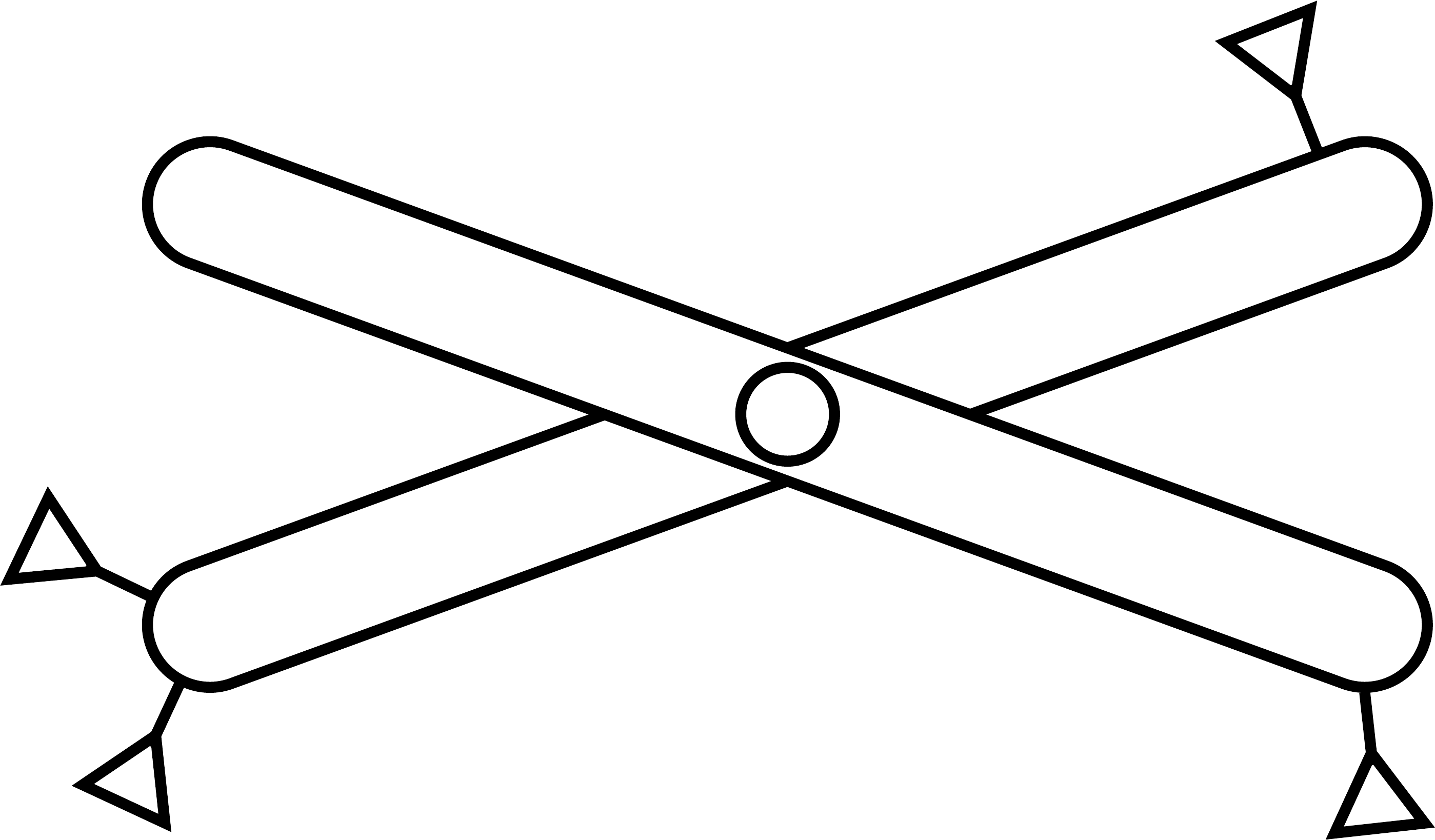}
    \setcounter{subfigure}{0}
    \caption{scissors}
    \label{fig:forbici}
  \end{subfigure}
  \begin{subfigure}{0.28\textwidth}
    \centering
    \includegraphics[width=\linewidth]{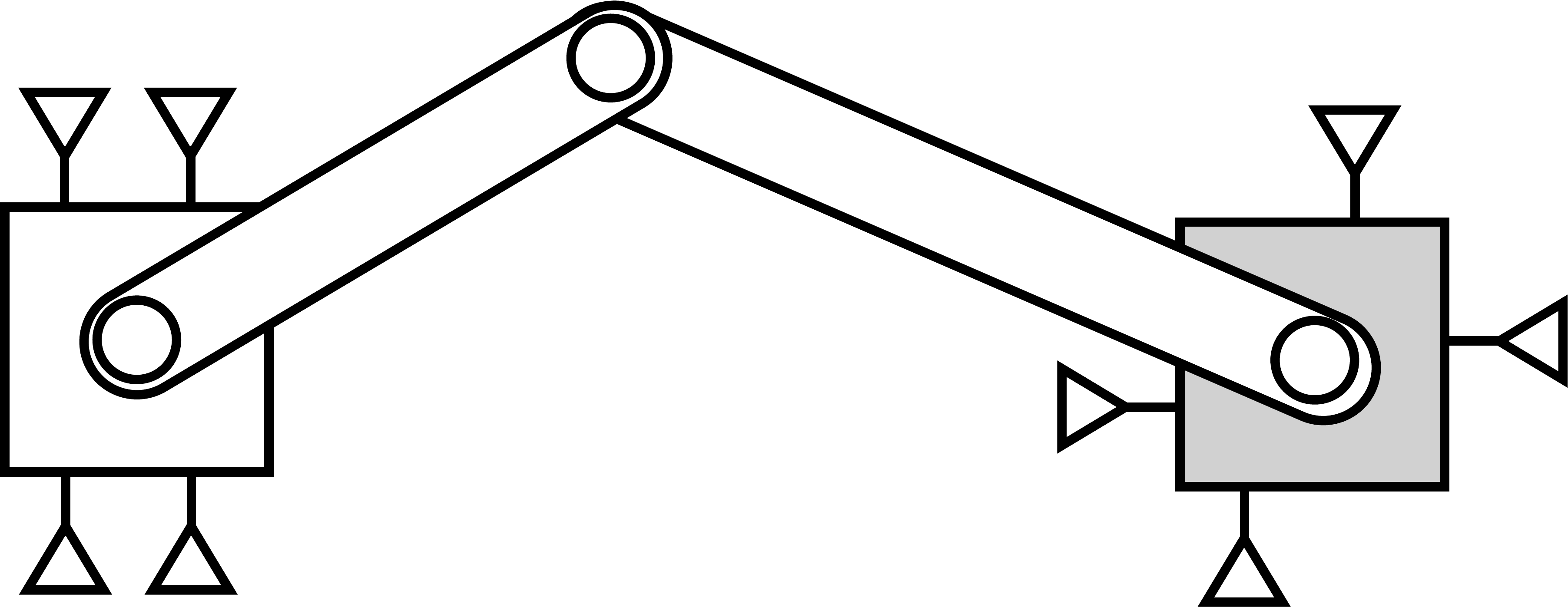}
    \setcounter{subfigure}{2}
    \caption{crankshaft}
    \label{fig:biella}
  \end{subfigure}
  \begin{subfigure}{0.25\textwidth}
    \centering
    \includegraphics[width=\linewidth]{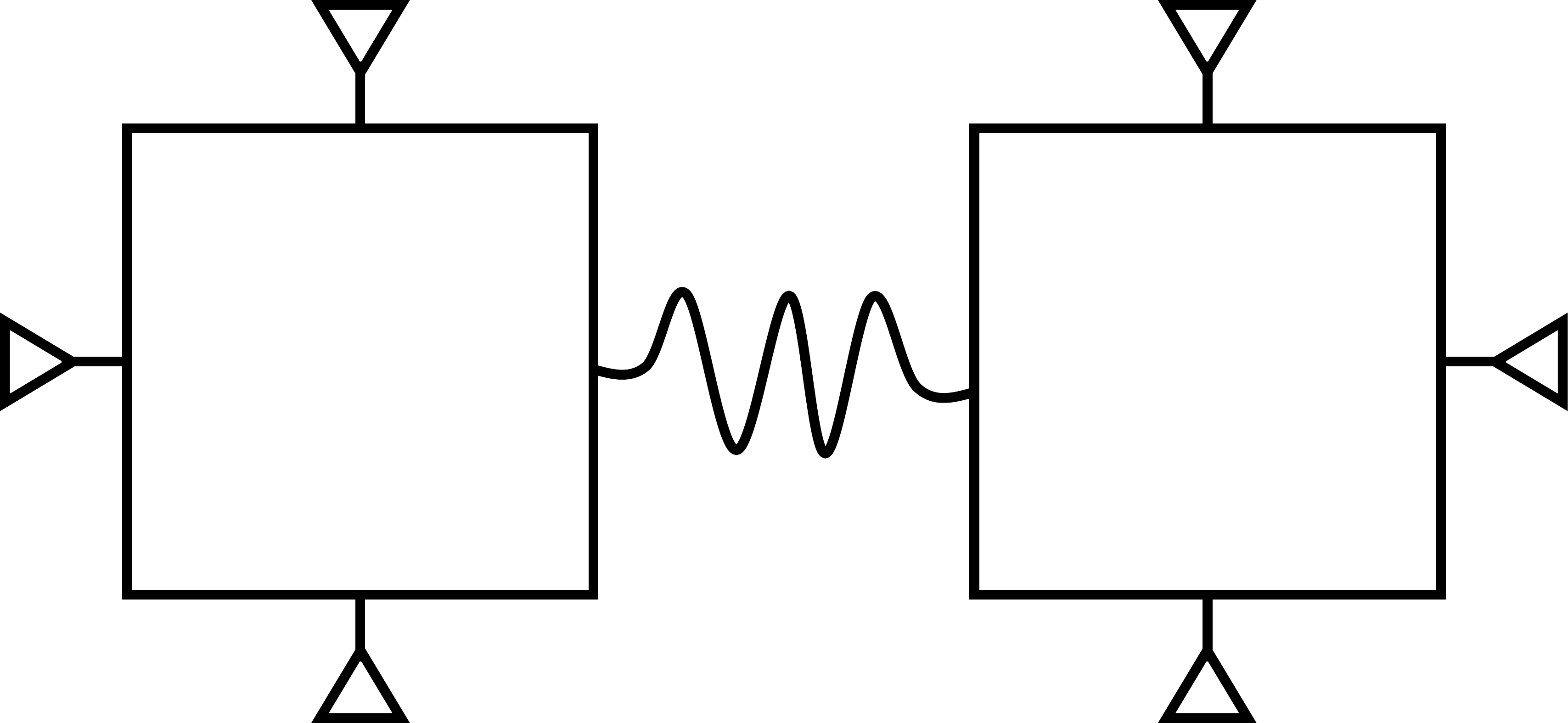}
    \setcounter{subfigure}{4}
    \caption{spring-bodies}
    \label{fig:fisarmonica}
  \end{subfigure} 
  \begin{subfigure}{0.20\textwidth}
    \centering
    \includegraphics[width=\linewidth]{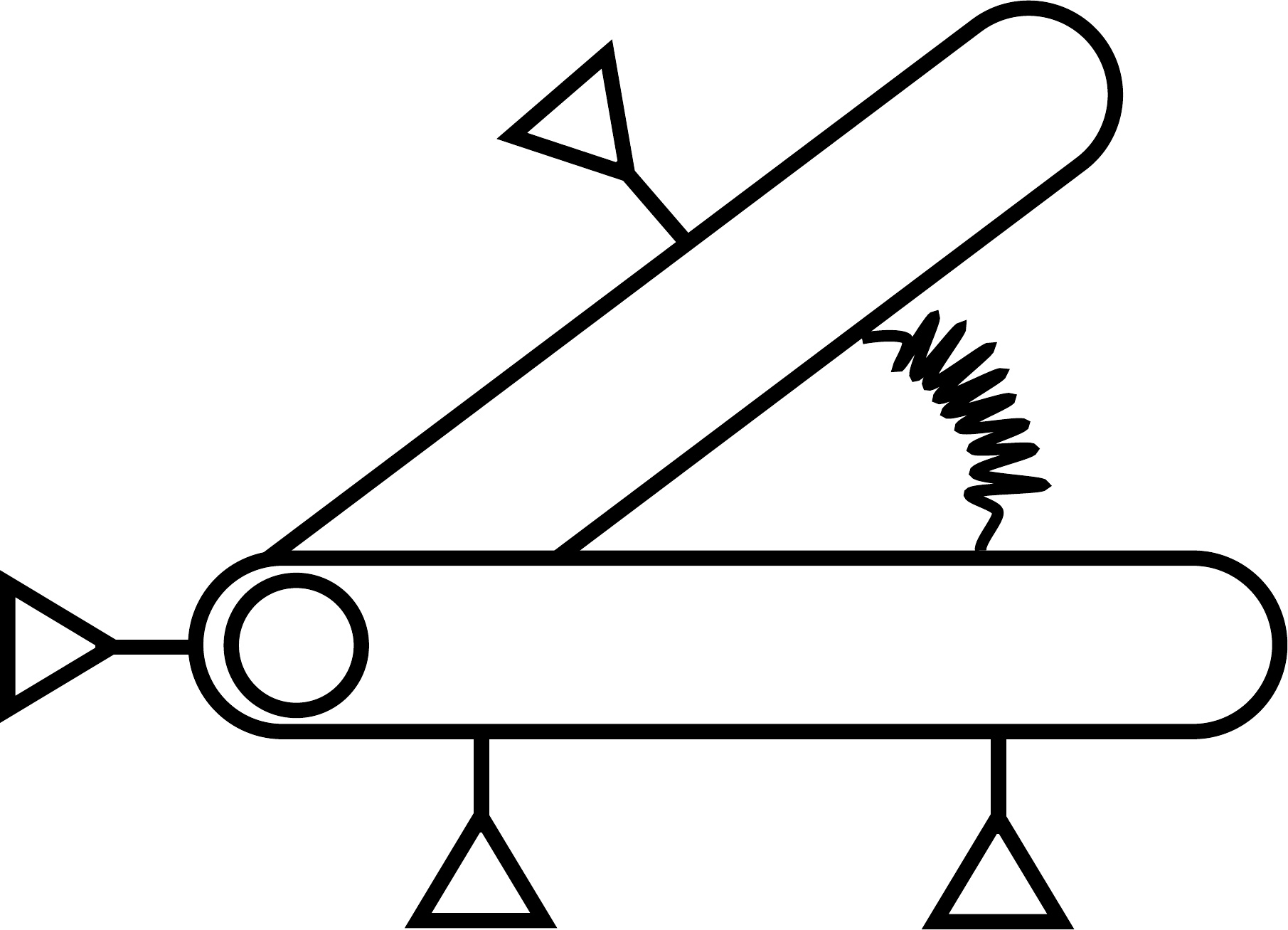}
    \setcounter{subfigure}{6}
    \caption{bellow}
    \label{fig:mantice}
  \end{subfigure}
  \\
  \vspace{0.3 cm}
  \begin{subfigure}{0.32\textwidth}
    \centering
    \includegraphics[width=\linewidth]{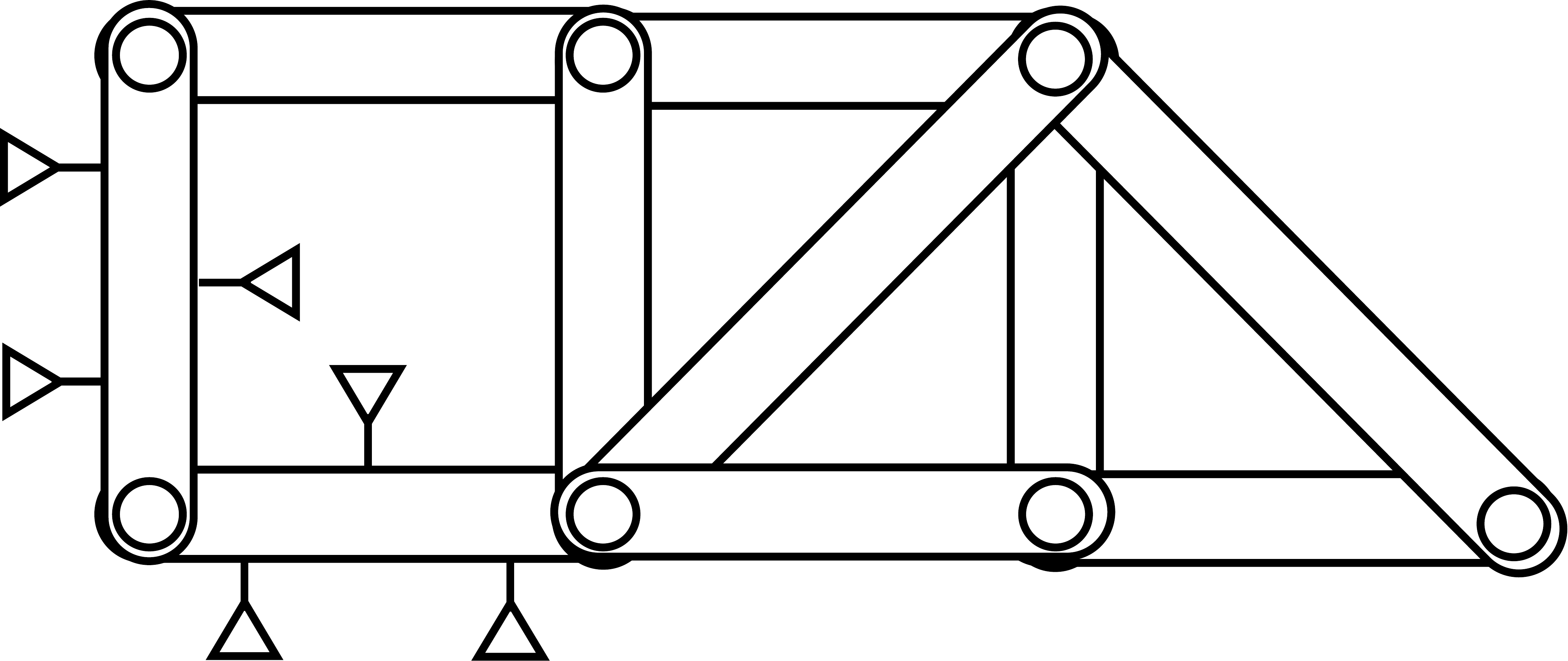}
    \setcounter{subfigure}{1}
    \caption{reticulated structure}
    \label{fig:retic}
  \end{subfigure} 
  \begin{subfigure}{0.18\textwidth}
    \centering
    \includegraphics[width=\linewidth]{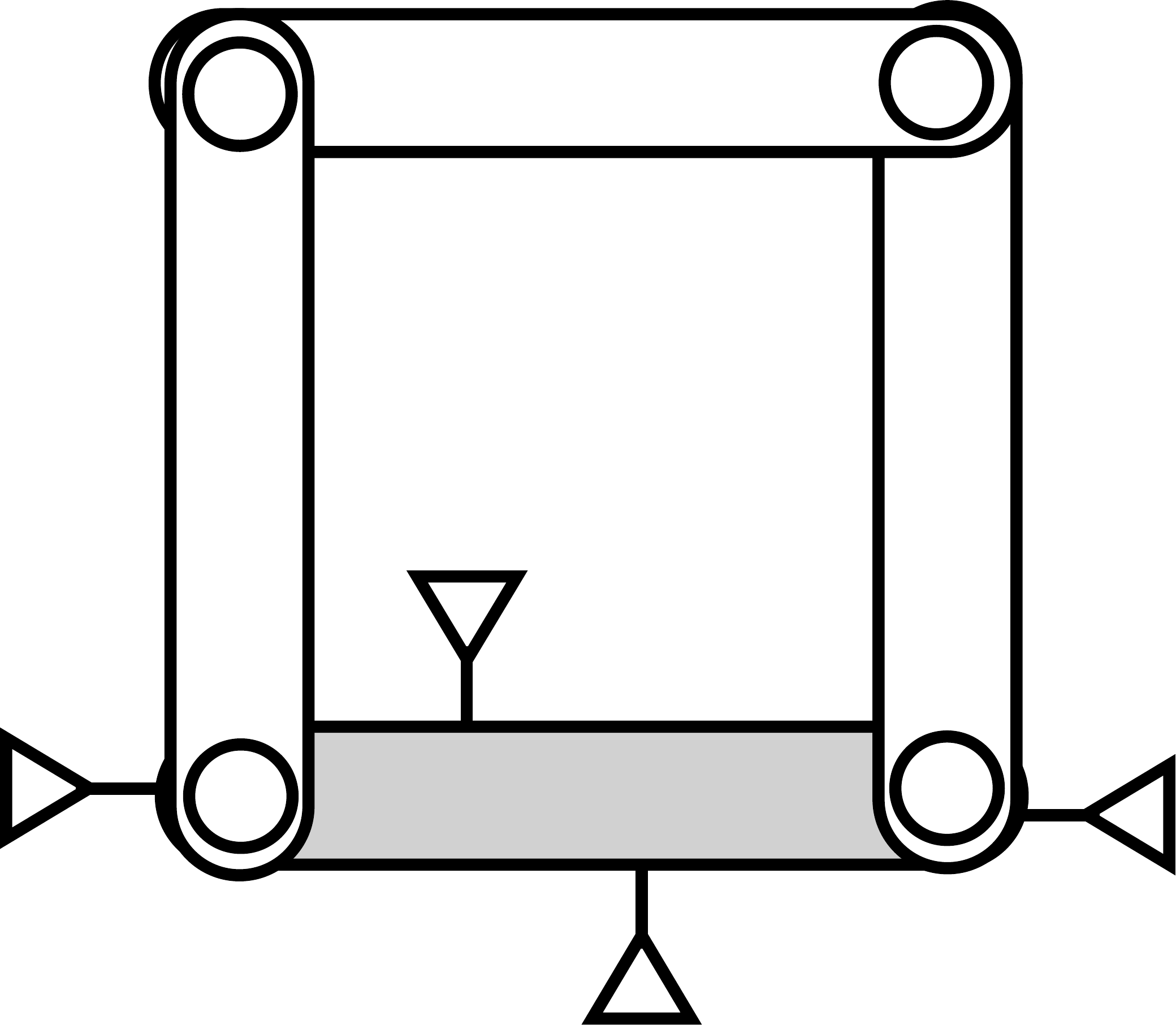}
    \setcounter{subfigure}{3}
    \caption{linkage}
    \label{fig:quad}
  \end{subfigure}
  \begin{subfigure}{0.18\textwidth}
    \centering
    \includegraphics[width=\linewidth]{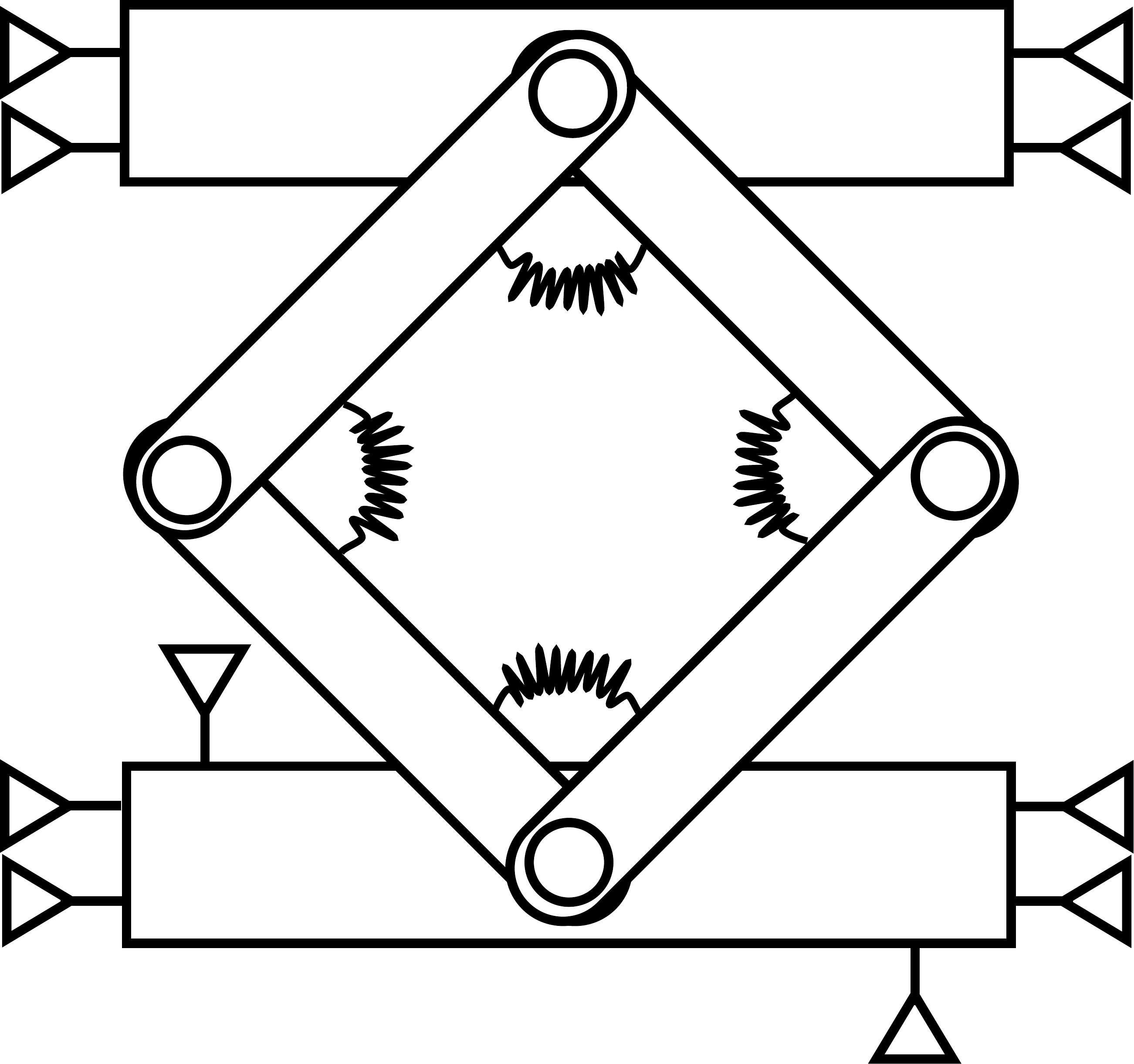}
    \setcounter{subfigure}{5}
    \caption{pantograph}
    \label{fig:pantog}
  \end{subfigure} 
  \begin{subfigure}{0.25\textwidth}
    \centering
    \includegraphics[width=\linewidth]{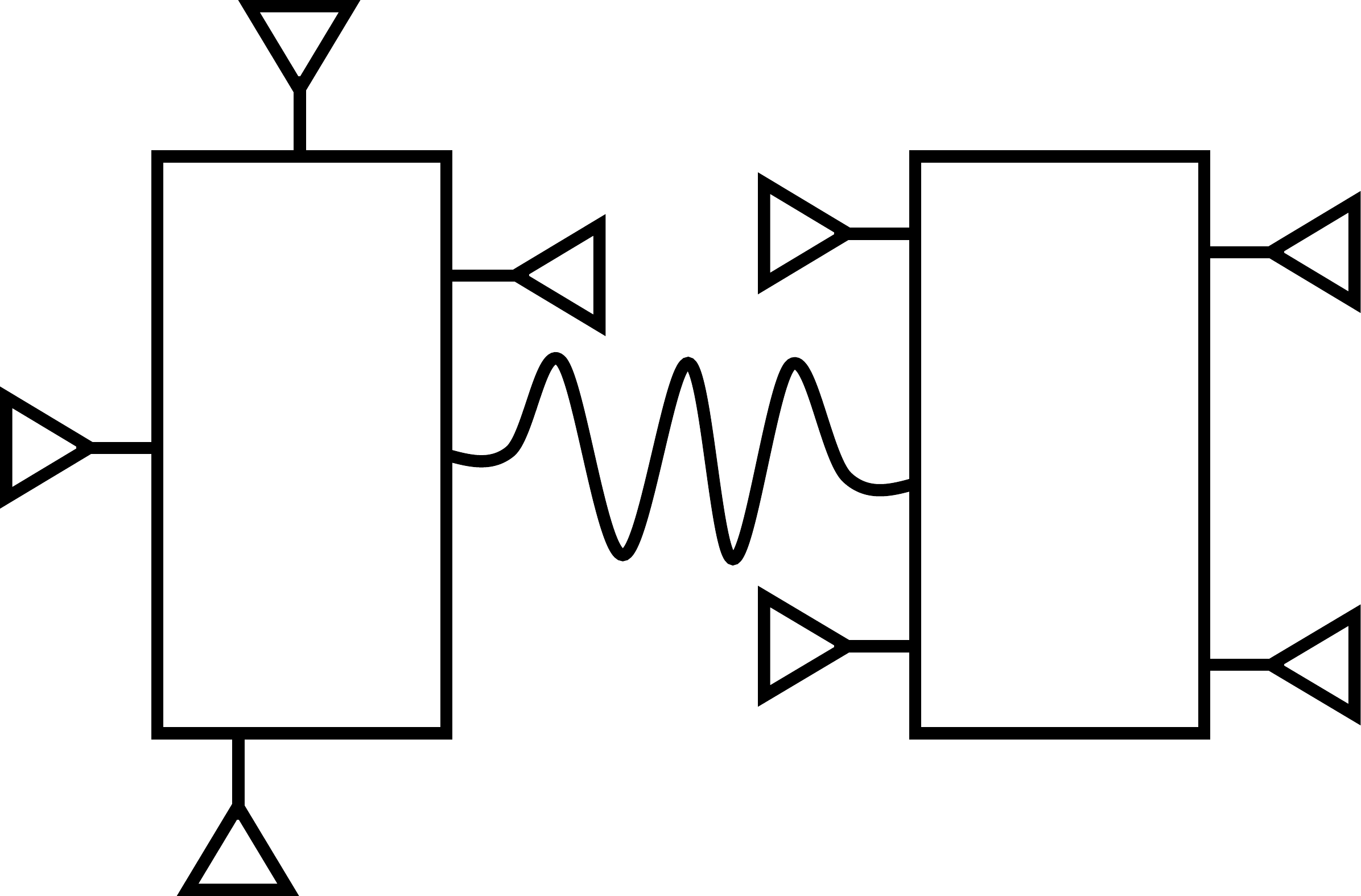}
    \setcounter{subfigure}{7}
    \caption{preloaded spring}
    \label{fig:inst}
  \end{subfigure} 
\caption{Articulated objects under different contact sets. The algorithm in section \ref{sec:tests_models} determines that \ref{fig:forbici} and \ref{fig:retic} are in strict form closure (i.e. immobilized, $V_f = \{0\})$; \ref{fig:biella} and \ref{fig:quad} are in selective form closure (gray parts are immobilized, other parts can move in $V_f$). Systems (\ref{fig:fisarmonica}, \ref{fig:pantog}, \ref{fig:mantice}, \ref{fig:inst}) include internal elastic elements with damping. While  \ref{fig:fisarmonica} and \ref{fig:pantog} are dynamically stable form closure, \ref{fig:mantice} is in dynamically stable partial form closure and \ref{fig:inst} is an unstable configuration, if we consider a spring preload. Please refer to Table \ref{tab:esempio_inst} for case \ref{fig:inst} calculations.}
\label{fig:bestiario}
\end{figure}

Equivalently, the condition of selective form closure can be compactly written as $V_f \subseteq \ker(B_j K), \forall j \in S$. This condition means that all motions that are allowed by the unilateral contacts are invisible on the selected bodies: the mechanism may still move, but the bodies in $S$ cannot undergo any instantaneous rigid-body motion. Strict form closure is recovered as the special case in which $V_f = \{0\} \subseteq \ker(K)$. This notion is useful because it separates the mobility of the whole mechanism from the mobility of its individual components. 
\autoref{fig:bestiario} shows some examples of classical articulated objects with different contact sets and internal viscoelastic arrangements. A deeper analysis of case \ref{fig:inst} is provided in \autoref{tab:esempio_inst}.

\begin{table}[h!]
\centering
\small
\setlength{\tabcolsep}{5pt}
\renewcommand{\arraystretch}{1.3}

\begin{tabular}{|c c|}
\hline
&\\[-4mm]
\multicolumn{2}{|c|}{
    \includegraphics[width=0.45\textwidth]{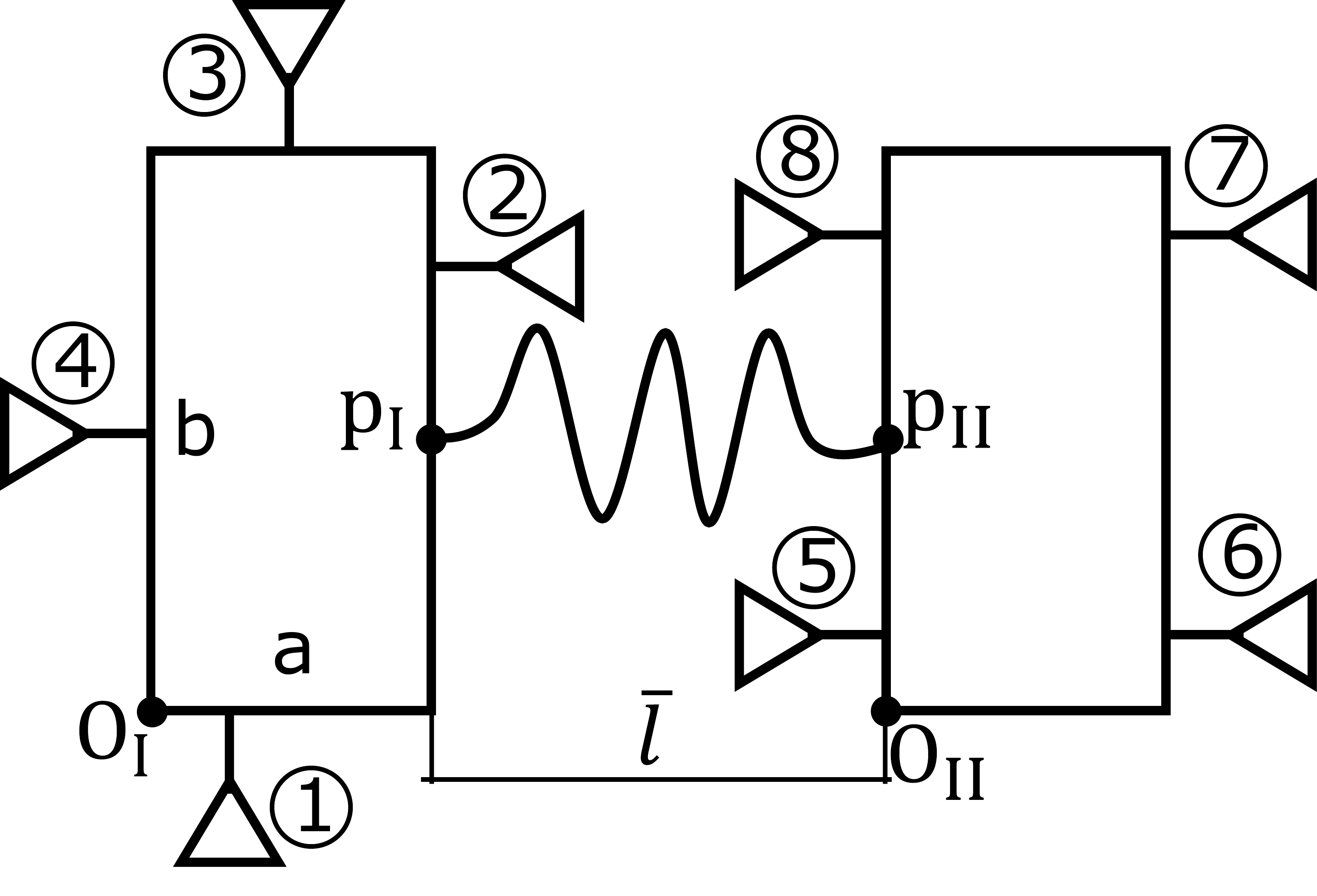}
}
\\[-2mm]
&\\[-2mm]

\hline
&\\[-4mm]
$\displaystyle
x=[x_I,y_I,\theta_I,x_{II},y_{II},\theta_{II}]^T
$
&
$\displaystyle
R_j=
\begin{bmatrix}
\cos\theta_j & -\sin\theta_j\\
\sin\theta_j &  \cos\theta_j
\end{bmatrix},
\quad j\in\{I,II\}
$
\\[-2mm]
&\\[-2mm]
\multicolumn{2}{|c|}{
$\displaystyle
[d_1\ \cdots\ d_8]=
\begin{bmatrix}
a/4 & a & a/2 & 0 & 0 & a & a & 0\\
0 & 3b/4 & b & b/2 & b/8 & b/8 & 7b/8 & 7b/8
\end{bmatrix}
$
}
\\[-2mm]
&\\[-2mm]

$\displaystyle
c_i=
\begin{cases}
[x_I,y_I]^T+R_I d_i, & i=1,\ldots,4,\\
[x_{II},y_{II}]^T+R_{II} d_i, & i=5,\ldots,8
\end{cases}
$
&
$\displaystyle
\mathcal G^T=
\left.
\frac{\partial c}{\partial x}
\right|_{\bar x}
$, $\bar x=0_6$
\\[-2mm]
&\\[-2mm]

\hline
&\\[-4mm]
$\displaystyle
\begin{gathered}
n_1=[0,1]^T, n_3=-[0,1]^T,\\
n_{2,6,7}=-[1,0]^T,\quad n_{4,5,8}=[1,0]^T
\end{gathered}
$
&
$
N=\operatorname{diag}(n_1,\ldots,n_8)
$
\\[-2mm]
&\\[-2mm]

\hline
&\\[-4mm]
\multicolumn{2}{|c|}{
$\displaystyle
V_f=
\operatorname{span}\{e_5=[0,0,0,0,1,0]^T\}
$
}
\\[-2mm]
&\\[-2mm]

\hline
&\\[-4mm]
$\displaystyle
\begin{aligned}
p_I&=[x_I,y_I]^T+R_I[a,b/2]^T,\\
p_{II}&=[x_{II},y_{II}]^T+R_{II}[0,b/2]^T
\end{aligned}
$
&
$\displaystyle
U(x)=
\frac{k}{2}
\left(\|p_{II}-p_I\|-l_0\right)^2,
\quad l_0>\bar l
$
\\[-2mm]
&\\[-2mm]

\hline
&\\[-4mm]
$\displaystyle
\bar\lambda=
k(l_0-\bar l)
[0,0,0,1,0,\tfrac12,\tfrac12,0]^T
$
&
$\displaystyle
V_{f,c}=V_f
$
\\[-2mm]
&\\[-2mm]

\hline
&\\[-4mm]
\multicolumn{2}{|c|}{
$\displaystyle
H_L=
\nabla^2U(\bar x)
-
\left.
\frac{\partial}{\partial x}
\left(
\bar\lambda^T N^T
\frac{\partial c}{\partial x}
\right)
\right|_{\bar x}
$
}
\\[-2mm]
&\\[-2mm]

\multicolumn{2}{|c|}{
$\displaystyle
e_5^T H_L e_5<0
\quad\Longrightarrow\quad
V_{f,cu}=V_{f,c}\neq\{0\}
\quad\Longrightarrow\quad
\text{\bfseries unstable grasp}
$
}
\\[-4mm]
&\\
\hline

\end{tabular}
\vspace{0.3cm}
\caption{Calculation for problem \ref{fig:inst}. The first row provides a detailed scheme of the example, while the second and third define the grasp matrix $\mathcal{G}$ and the normal contact matrix $N$, respectively, from which ($V_f$) is evaluated. Following the algorithm in Sec. \ref{sec:tests_models} the internal potential energy $U(x)$ is defined, considering the spring preload ($l_0>\bar l$). The stationarity condition is verified through $\bar{\lambda}$, and $V_{f,c}$ is computed. Finally, the Hessian provides information on constrained-equilibrium stability: in this example, $V_{f,cu}=V_{f,c}\neq{0}$, so the grasp is unstable. Such conclusion is confirmed by metrics \ref{eq:stability_margin} $\mu_{W} = -2k<0$, $W=I_6$.}
\label{tab:esempio_inst}
\end{table}

\section{Form closure for finitely  parametrized deformable objects}
\label{Soft_sec}
Let a finitely parametrized deformable object be subject to a set of unilateral contact constraints. 

As discussed in Section \ref{sec:tests_models}, at the reference configuration $\bar{x}$, the stacked unilateral contact constraints can be written as $ N^T \mathcal{G}^T\dot x \geq 0$. This description is formally identical to the one used for rigid and articulated objects. The essential difference lies in the dimension of the configuration space, hence the number of rows of $\mathcal{G}$. 
In the limit of increasingly refined models, a fixed finite number of contact points cannot generally form close a deformable object, as shown in the following example. 

\begin{figure}[ht]
 \centering
  \begin{subfigure}{0.24\textwidth}
    \centering
    \includegraphics[width=\linewidth]{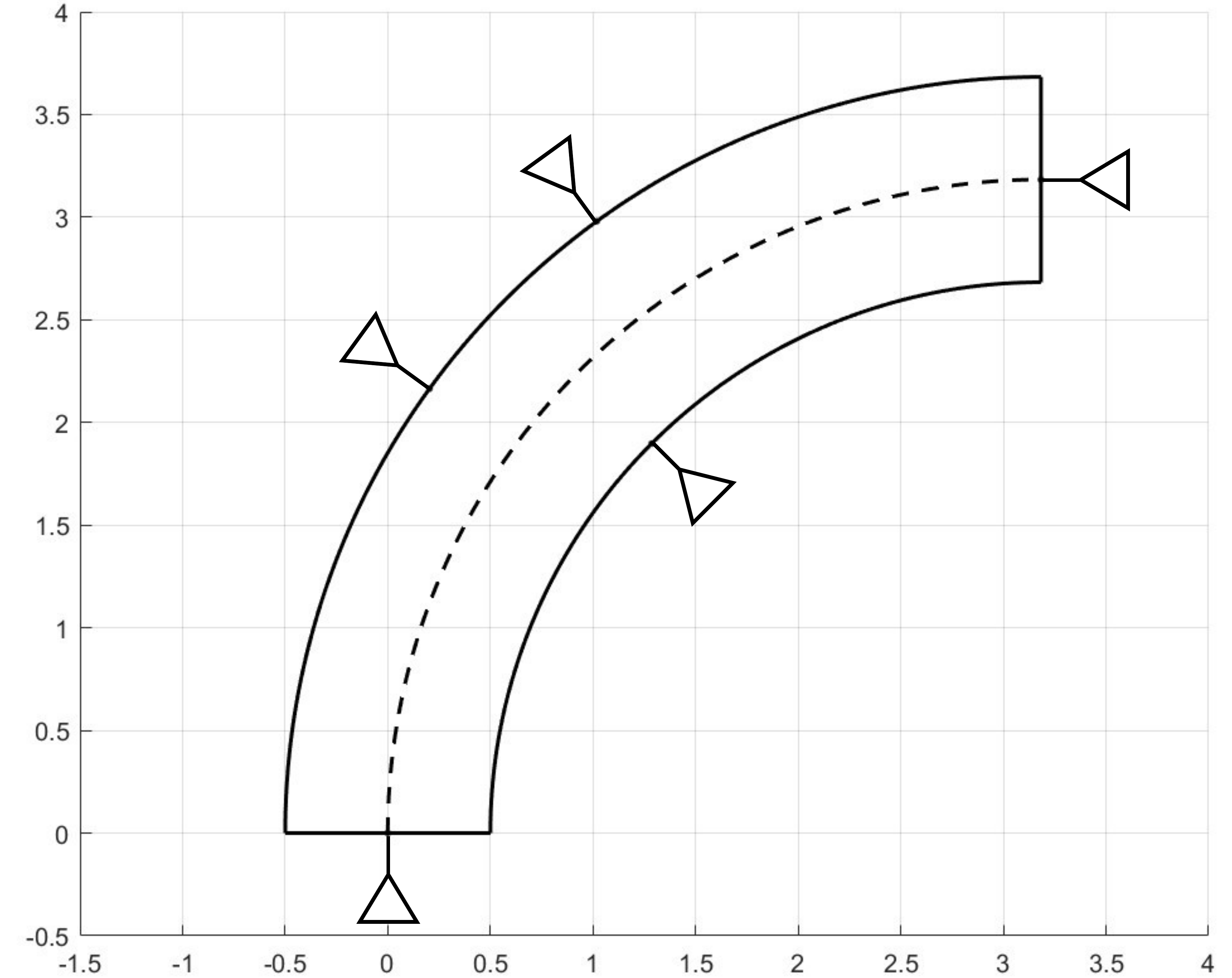}
    \caption{} \label{fig:CC}
  \end{subfigure} \hfill
  \begin{subfigure}{0.24\textwidth}
    \centering
    \includegraphics[width=\linewidth]{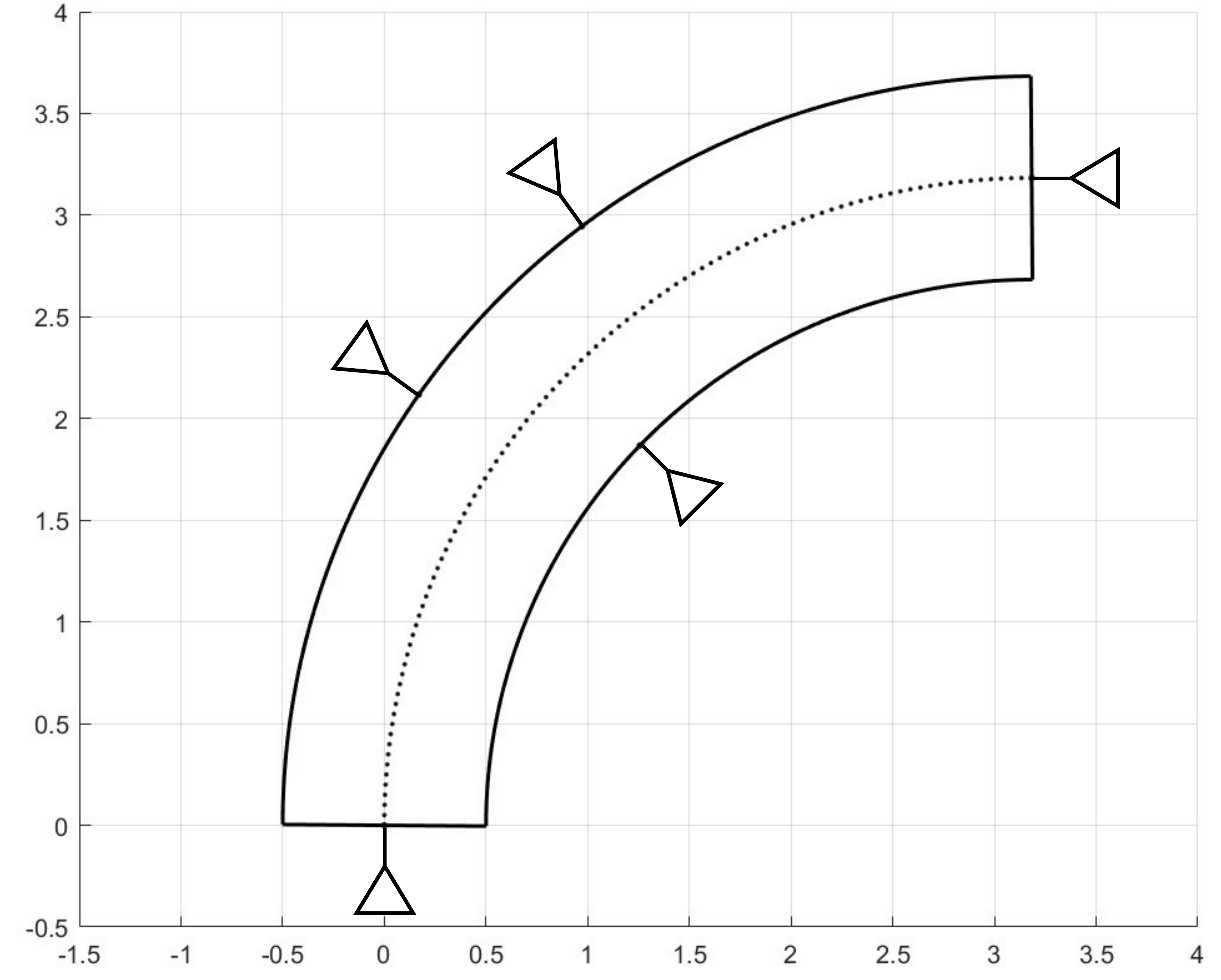}
    \caption{} \label{fig:GVS}
  \end{subfigure}\hfill
  \begin{subfigure}{0.24\textwidth}
  \centering
  \includegraphics[width=\linewidth]{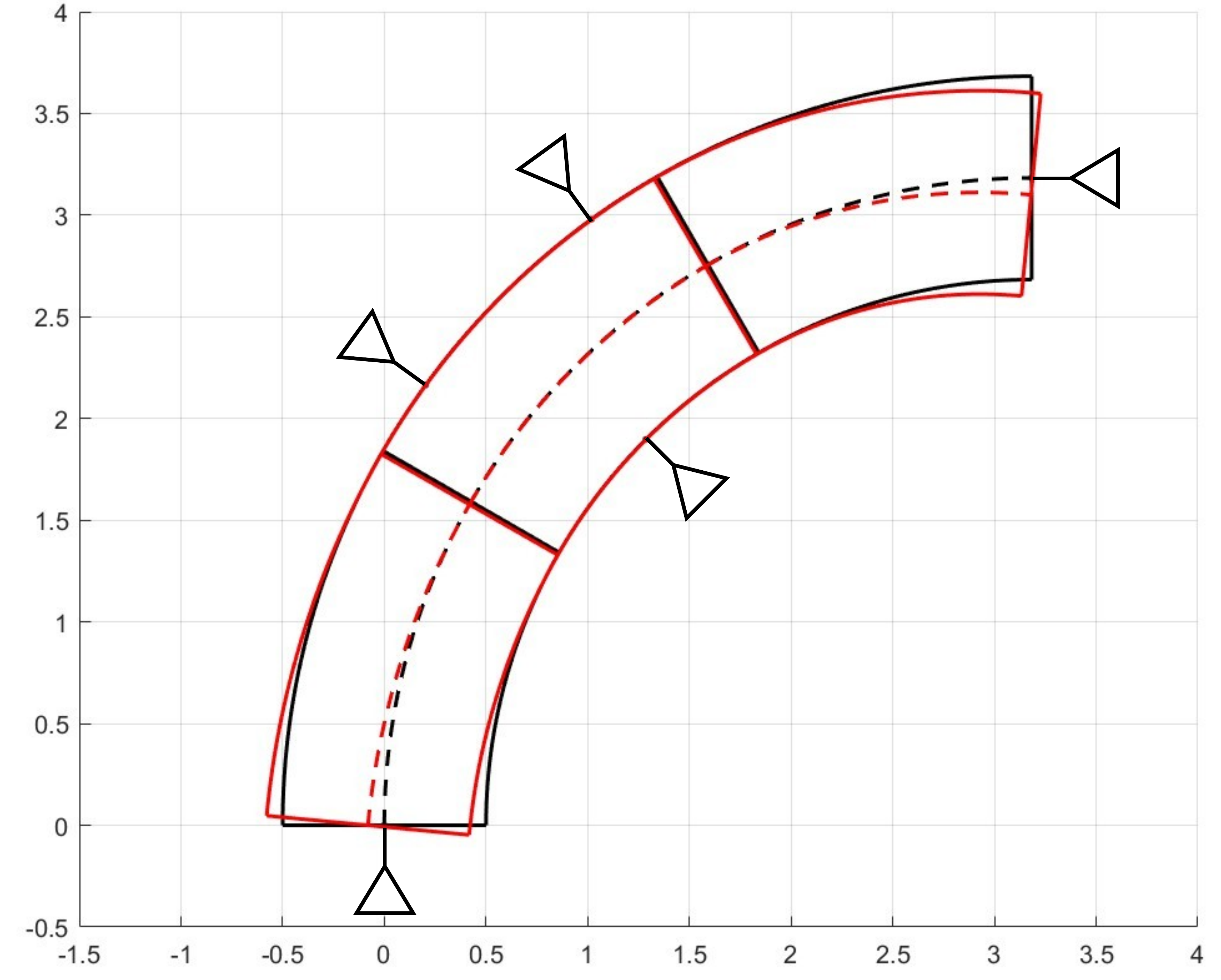}
  \caption{} \label{fig:3PCCred}
  \end{subfigure}\hfill 
  \begin{subfigure}{0.24\textwidth}
  \centering
  \includegraphics[width=\linewidth]{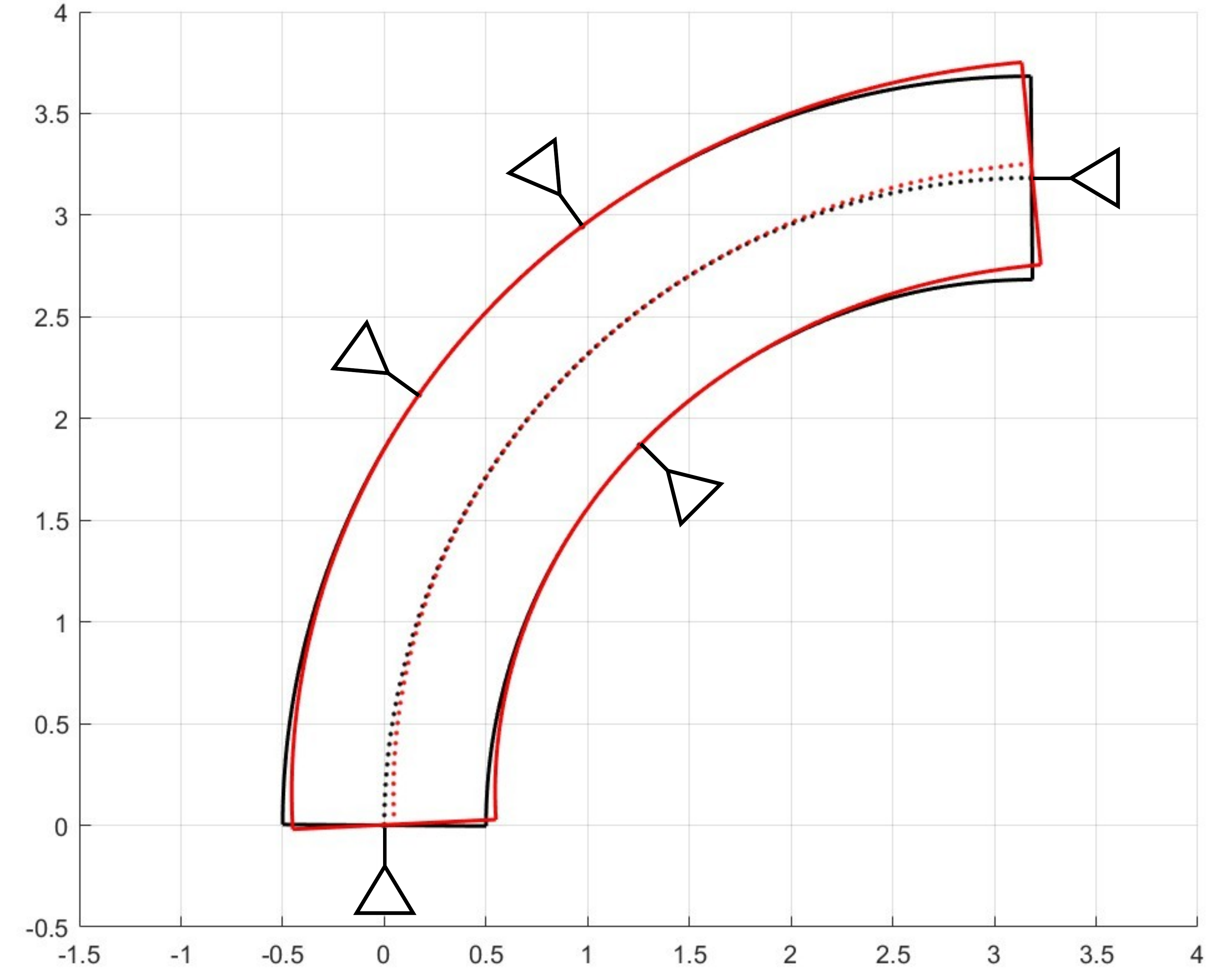}
  \caption{} \label{fig:3GVSred}
  \end{subfigure}
 \caption{Effect of model refinement on the same contact arrangement. A contact set that form closes a single CC model \ref{fig:CC} and a one parameter GVS model \ref{fig:GVS} fails as soon as additional deformation parameters are introduced. The red shapes in \ref{fig:3PCCred} and \ref{fig:3GVSred} represent an admissible motion that is not excluded by the contact set.}
 \label{fig:refinement}
 \end{figure}

Consider a linear deformable object (LDO) on a planar surface, modeled as a piecewise constant curvature (PCC) \ref{fig:CC} and through the geometrical variable strain (GVS) parametrization \ref{fig:GVS}. Its configuration is described by $x=[p_b,q]$, where in both cases $p_b$ describes the floating base and $q$ collects the deformation parameters. See table \ref{tab:cc_pcc_gvs} for different meanings of $q$.

\begin{table}[h!]
\centering
\renewcommand{\arraystretch}{1.4} 
\begin{tabular}{|c|c|}
\hline
\textbf{Single CC model} & \textbf{Single parameter GVS} \\
($q=\kappa$) & ($q=\epsilon_b$) \\
\hline
$\kappa$: beam constant curvature & $\epsilon_b$: uniform bending strain \\
\hline
\textbf{Three PCC model} & \textbf{Three parameters GVS} \\
($q=[\kappa_1,\kappa_2,\kappa_3]$) & ($q=[\epsilon_{b1},\epsilon_{b2},\epsilon_{b3}]$) \\
\hline
$\kappa_1$: first piece curvature & $\epsilon_{b1}$: uniform bending strain \\
$\kappa_2$: second piece curvature & $\epsilon_{b2}$: linear bending strain \\
$\kappa_3$: third piece curvature & $\epsilon_{b3}$: quadratic bending strain\\
\hline 
\end{tabular}
\vspace{0.3cm}
\caption{Variable $q$ meaning depending on CC/PCC curvature models or GVS parametrization.}
\label{tab:cc_pcc_gvs}
\end{table}
At first, both models have $d=4$ total degrees of freedom. According to Reuleaux-Somov proposition, it is possible to form restrain this beam with $d+1=5$ contacts. A suitable arrangement of five contacts can therefore strict form close the objects modeled in these two specific ways, as shown in Fig.\ref{fig:CC} and \ref{fig:GVS}. The kinematic description of the LDO is taken from \cite{webster2010design} for the PCC models and from \cite{boyer2020dynamics} for the GVS parametrization. Calculations are omitted for the sake of space.

  Now consider a refinement for both models of the same physical beam with the same contacts. In the PCC case the refinement is obtained by increasing the number of pieces, while in the GVS case higher order functional bases of the bending strain are considered (\autoref{tab:cc_pcc_gvs}). In any case, the configuration vector contains additional parameters and the dimension $d$ increases. The same five contacts are no longer sufficient to constrain every possible act of motion of the beam (Fig. \ref{fig:3PCCred} and \ref{fig:3GVSred}).  
This example shows that strict form closure of deformable objects cannot be discussed independently of the adopted model resolution. A contact set may be strict for a coarse parametrization, but only partial for a refined one. As the number of deformation degrees of freedom grows, the relevant question becomes whether contact admissible motions are dynamically stable.

\begin{figure}[h!]
 \centering
  \begin{subfigure}{0.3\textwidth}
    \centering
    \includegraphics[width=\linewidth]{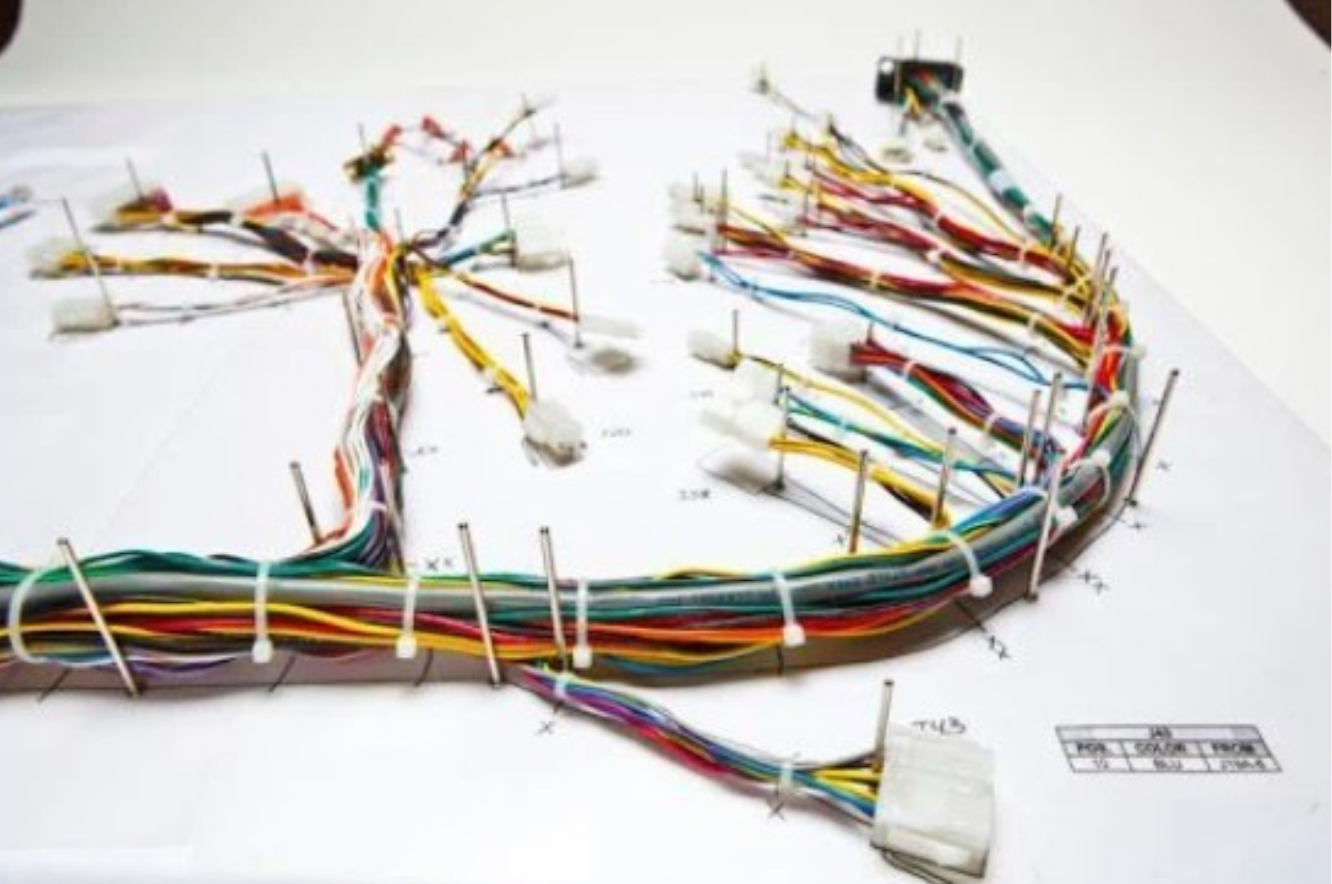}
    \caption{} \label{fig:har}
  \end{subfigure} 
  \begin{subfigure}{0.32\textwidth}
    \centering
    \includegraphics[width=\linewidth]{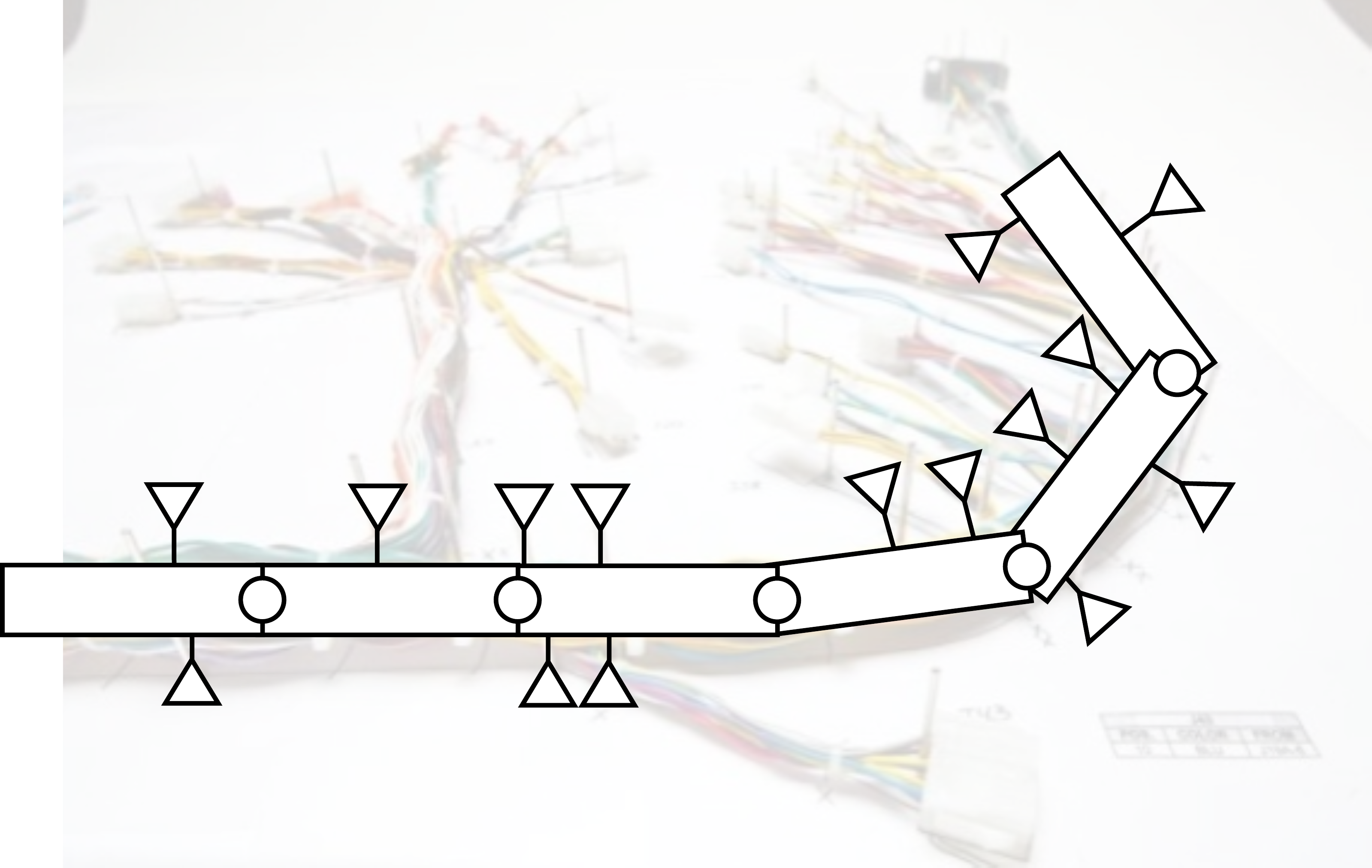}
    \caption{} \label{fig:art_1}
  \end{subfigure}
  \begin{subfigure}{0.32\textwidth}
    \centering
    \includegraphics[width=\linewidth]{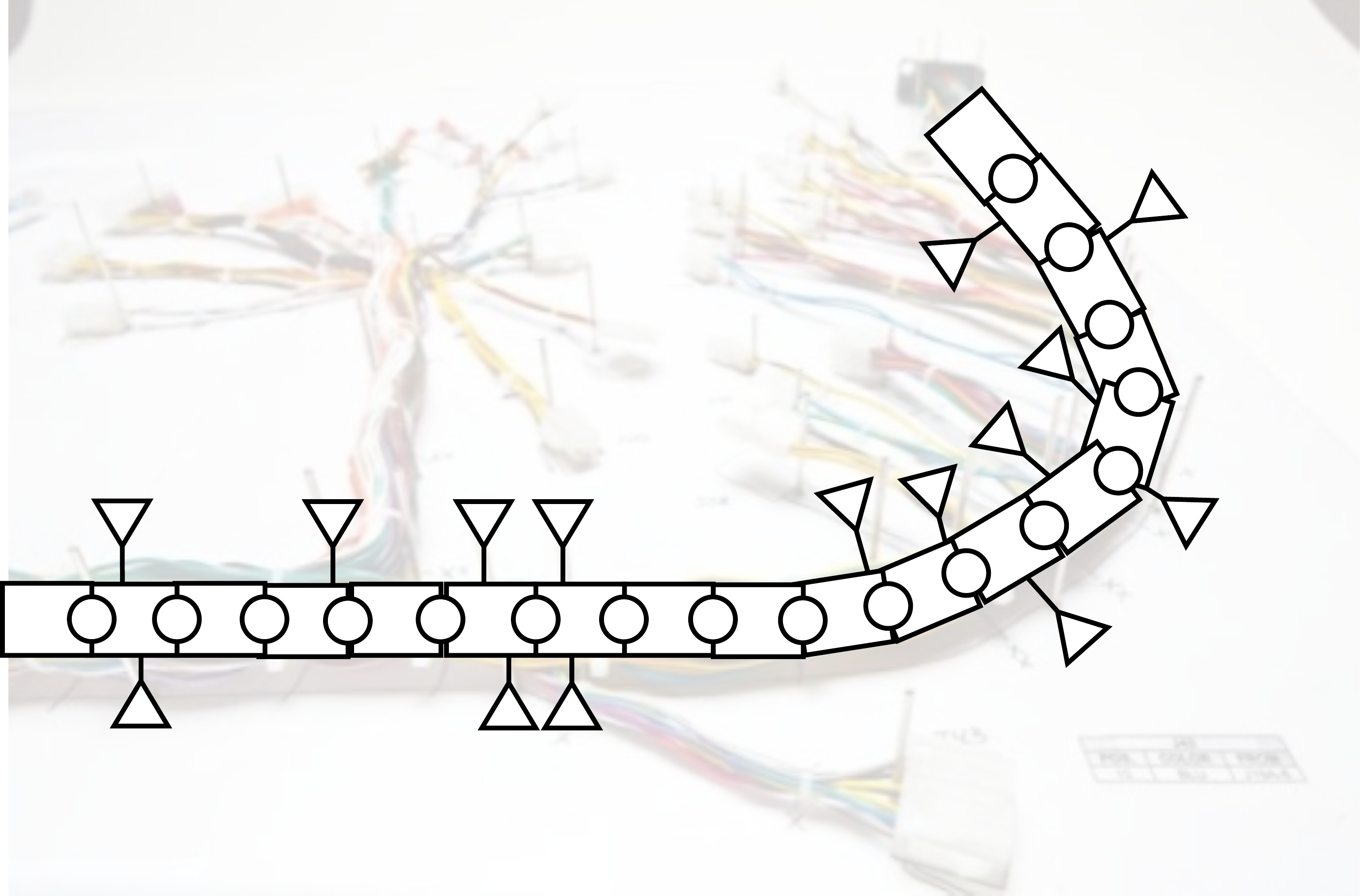}
    \caption{} \label{fig:art_2}
  \end{subfigure} 
  \begin{subfigure}{0.32\textwidth}
    \centering
    \includegraphics[width=\linewidth]{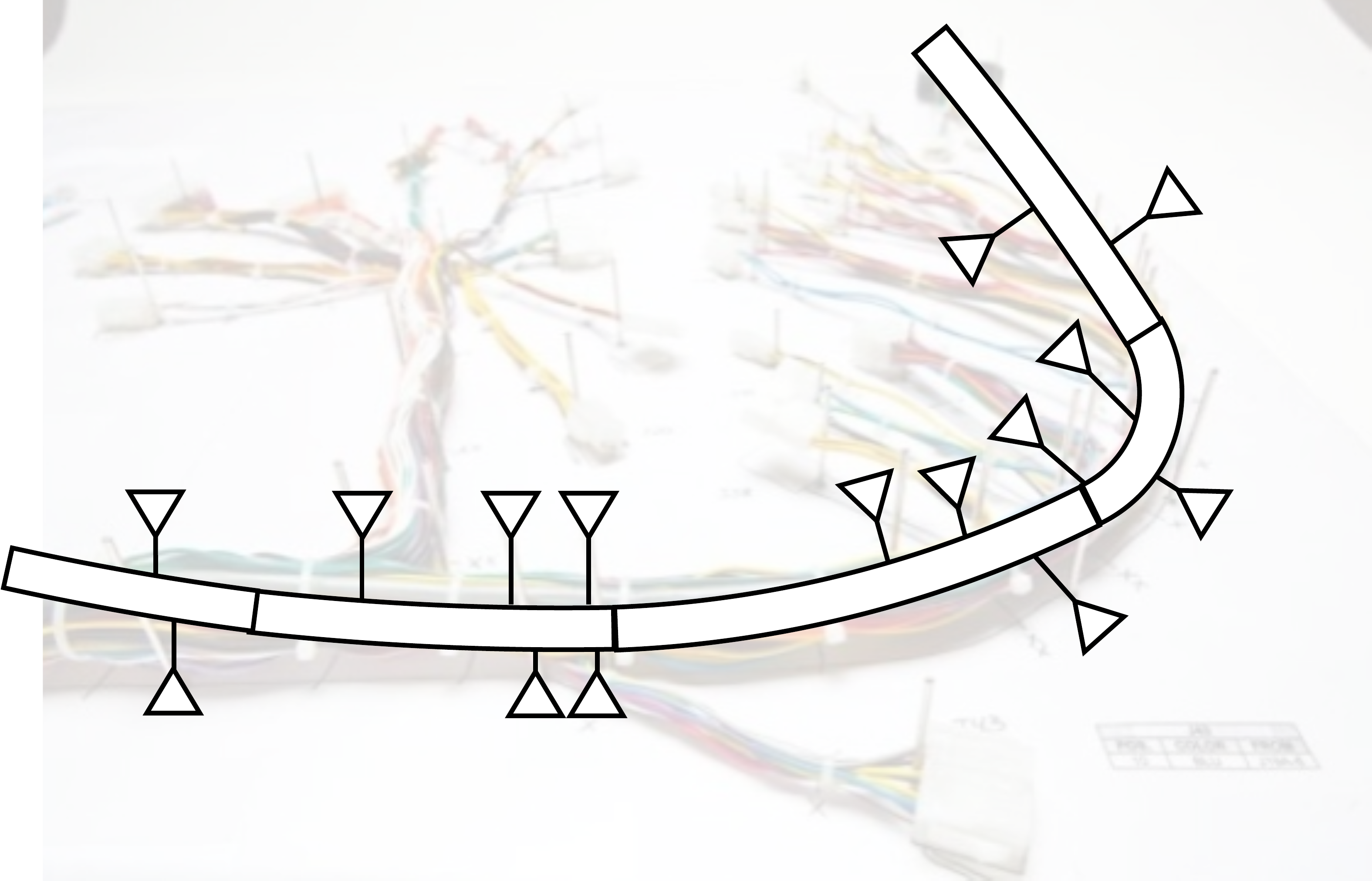}
    \caption{} \label{fig:CC_1}
  \end{subfigure}
  \begin{subfigure}{0.32\textwidth}
    \centering
    \includegraphics[width=\linewidth]{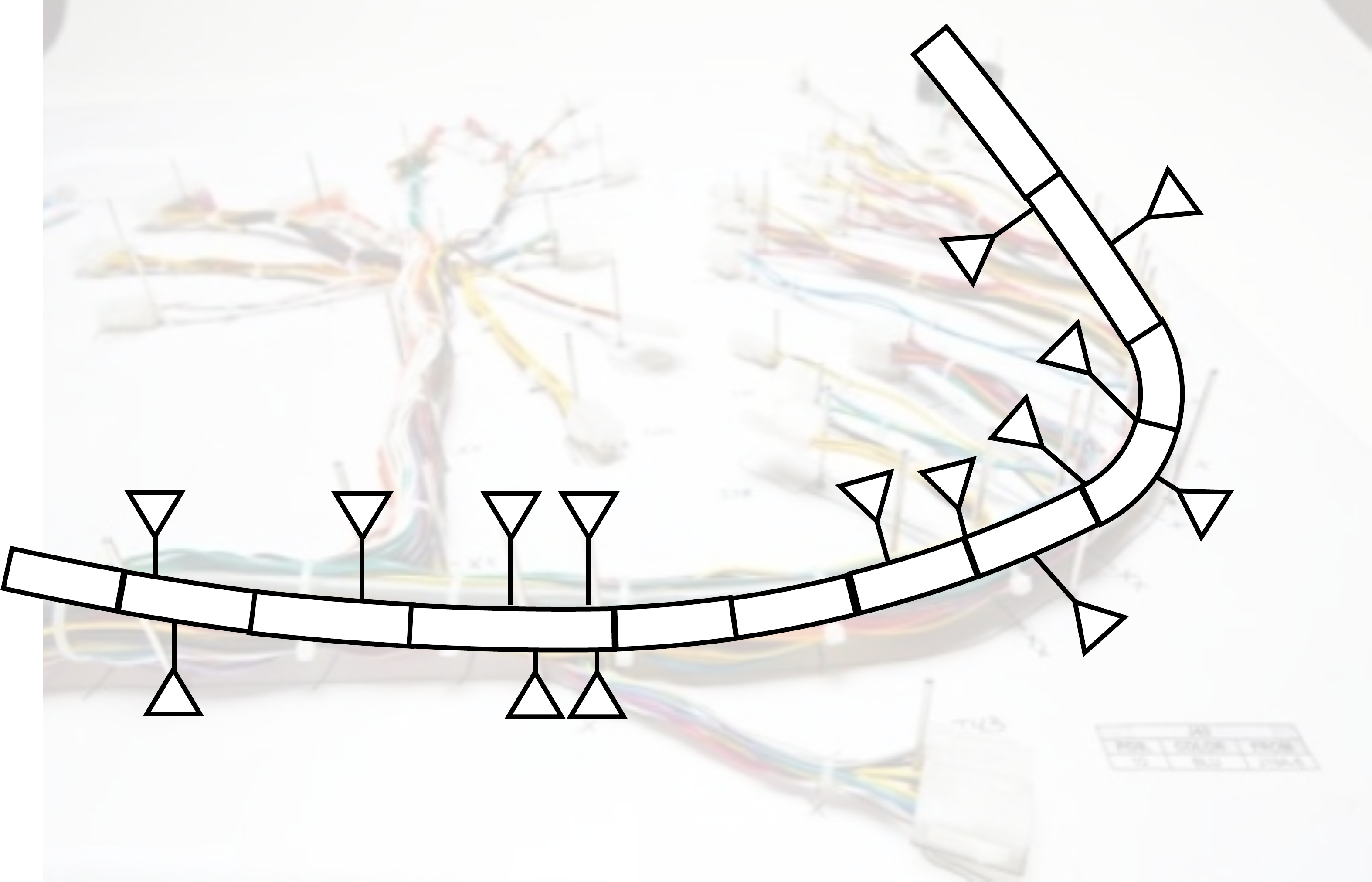}
    \caption{} \label{fig:CC_2}
  \end{subfigure} 
  \begin{subfigure}{0.32\textwidth}
    \centering
    \includegraphics[width=\linewidth]{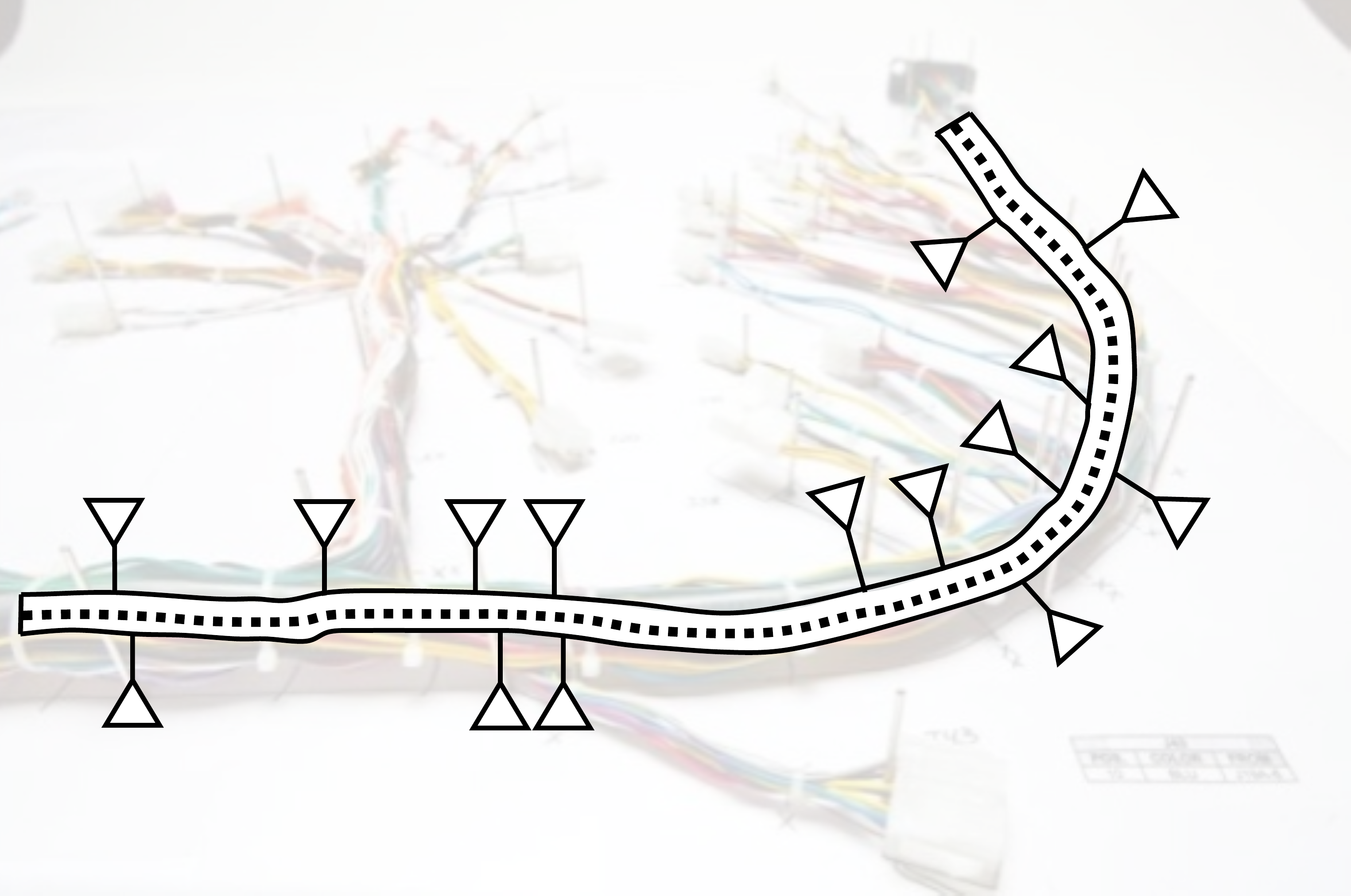}
    \caption{} \label{fig:hGVS}
  \end{subfigure}
 \caption{A cable harness fixturing example. The harness is modeled as a linear deformable object with internal elasticity and dissipative effects. Elastic articulated model, \ref{fig:art_1} \ref{fig:art_2}, PCC parametrization, \ref{fig:CC_1} \ref{fig:CC_2}, and GVS model, \ref{fig:hGVS}, are used to analyze the problem. 
 $V_{f}=\{0\}$ for coarse approximations of the cable harness (\ref{fig:art_1}, \ref{fig:CC_1}), while grows up as the model refinement increases (\ref{fig:art_2}, \ref{fig:CC_2}, \ref{fig:hGVS}). In any case, $V_{f,cu}=\{0\}$ and $V_{f,cp}=\{0\}$, hence the cable harness is in dynamically stable form closure.}
 \label{fig:cable_harness}
\end{figure}

The algorithm described in Section \ref{sec:tests_models} can be applied. Assuming that the configurations shown in Fig. \ref{fig:refinement} are the references for internal elastic energy, the stiffness matrices associated with the PCC and GVS models can be introduced. The remaining free motions are, then, tested through the aforementioned criterion. In the considered example both $V_{f,cu}=\{0\}$ and $V_{f,cp}=\{0\}$, because all contact admissible displacements involve deformation modes that increase the internal elastic energy. Therefore, the LDO is in dynamically stable form closure. Another practical example of form closure analysis is cable harness fixturing, Fig.~\ref{fig:cable_harness}. A cable harness is a bundle of cables and must be held in place during assembly operations. The form closure tests of Section \ref{sec:tests_models} can be used to determine form closure property of the pin arrangement.

\section{Conclusion}
In this paper we introduced a generalization of form closure concepts beyond the classical rigid body setting. We showed that the same algebraic structure and algorithmic tools can be recovered for finite dimensional models of articulated and deformable objects. In articulated systems, this also leads to the notion of selective form closure.

As the model resolution increases, a finite number of contacts cannot constrain all admissible motions. To address the limitations of the purely kinematic viewpoint, we introduced the concept of \textit{dynamically stable form closure} and \textit{dynamically stable partial form closure}, providing an algorithm to test them. The form-closure procedures proposed here provide local conditions that have to be guaranteed in manipulation planning and fixturing design.
  
We believe that these tools relate classical grasping theory, deformable object manipulation and fixturing of compliant systems.

\section*{Acknowledgment}
Funded by the European Union under the Horizon Europe Programme, Grant Agreement No. 101189600 (FlexCycle). Views and opinions expressed are however those of the author(s) only and do not necessarily reflect those of the European Union or the European Commission. Neither the European Union nor the granting authority can be held responsible for them.
This work was supported by the Italian Ministry of Research, under the complementary actions to the NRRP “Fit4MedRob-FitforMedicalRobotics” Grant (\#PNC0000007).

\bibliographystyle{IEEEtran}
\bibliography{references}

\end{document}